%% file: camera_ready.tex
\documentclass{article} 
\usepackage{iclr2027_conference,times}

\input{math_commands.tex}

\usepackage{url}
\usepackage{booktabs}       
\usepackage{amsfonts}       
\usepackage{nicefrac}       
\usepackage{microtype}      
\usepackage{graphicx} 
\usepackage{amsmath}
\usepackage{multirow}
\usepackage{subcaption} 
\usepackage{enumitem}
\usepackage{wrapfig}
\usepackage{algorithm}
\usepackage{algpseudocode}

\usepackage{makecell}
\usepackage{adjustbox}
\usepackage[table]{xcolor}

\usepackage[
    colorlinks=true,
    linkcolor=red,
    citecolor=blue,
    urlcolor=blue
]{hyperref}

\definecolor{bestred}{HTML}{FF0000}
\definecolor{secondblue}{HTML}{3531FF}

\newcommand{\RB}[1]{\textcolor{black}{\textbf{}#1}}

\newcommand{\best}[1]{\textcolor{bestred}{#1}}
\newcommand{\second}[1]{\textcolor{secondblue}{#1}}

\title{VanishGS: Dual-Path Modeling of Primitive Disappearance for Pruning 3D Gaussian Splatting}

\author{
Zhang Chen$^{1, 2}$,
Mengting Yu$^{1}$,
Shuai Wan$^{1,\dagger}$,
Fuzheng Yang$^{3}$,
Junhui Hou$^{2,\dagger}$\\
$^{1}$School of Electronics and Information, Northwestern Polytechnical University \\
$^{2}$Department of Computer Science, City University of Hong Kong \\
$^{3}$School of Telecommunication Engineering, Xidian University\\
$^{\dagger}$Corresponding author.\\
}

\iclrfinalcopy

\begin{document}

\maketitle

\begin{abstract}
While 3D Gaussian Splatting (3DGS) enables high-quality real-time novel view synthesis, its reliance on millions of Gaussian primitives leads to substantial storage and computational overhead. Existing post-pruning methods typically estimate primitive importance from rendering contribution, heuristic attributes, or generic parameter sensitivity, which do not directly measure the rendering distortion caused by removing a Gaussian, potentially leading to inaccurate importance estimation. In this paper, we propose \textbf{VanishGS}, a post-pruning framework that estimates Gaussian importance by the rendering distortion induced by its disappearance. To capture this effect, we model Gaussian disappearance through two paths, \emph{opacity dissolution} and \emph{geometric collapse}, characterizing its rendering impact from both appearance and geometric perspectives. We estimate the directional distortion along these pruning perturbations using the Gauss--Newton matrix and efficiently approximate the required diagonal entries through randomized projections. By measuring the cost of removing each Gaussian, VanishGS provides an importance criterion that is better aligned with the pruning objective. Extensive experiments across multiple benchmarks and pruning ratios demonstrate that VanishGS consistently preserves higher rendering quality. Moreover, VanishGS can be integrated into existing post compression pipelines, further demonstrating its generality as a plug-and-play pruning strategy. Project page: \url{https://zhangchen2022.github.io/VanishGS/}
\end{abstract}

\section{Introduction}

3D Gaussian Splatting (3DGS)~\citep{kerbl20233d} has emerged as a transformative technique for novel view synthesis (NVS)~\citep{barron2022mipnerf360}, achieving an unprecedented balance between real-time rendering speed and photorealistic fidelity~\citep{chen2025pcgs,chen2024fast}.
3DGS represents a scene using an explicit set of millions of Gaussian primitives. However, due to its large parameter scale and weak structural constraints during optimization, this explicit representation comes at a substantial storage cost, often requiring hundreds of megabytes for a single scene~\citep{duisterhof2024deformgs,chen2025haifgs,chen2024hac}. Such a memory footprint severely limits deployment on resource-constrained devices~\citep{navaneet2024compgs,huang2025hierarchical,lei2025mosca,jiang2024hifi4g}. Therefore, reducing the number of redundant Gaussian primitives while preserving rendering quality remains a critical challenge for efficient 3DGS representation~\citep{kong2025efficient,ali2024trimming,papantonakis2024reducing,chen2025megs}.

Pruning is a key strategy for reducing redundancy in 3DGS while preserving its real-time rendering efficiency~\citep{hanson2025speedy,lee2025optimized}. Recent approaches prune Gaussian primitives according to estimated importance. Early strategies, including opacity-based pruning in vanilla 3DGS~\citep{kerbl20233d}, rely on individual primitive attributes, while EAGLES~\citep{girish2024eagles}, LightGaussian~\citep{fan2024lightgaussian}, and MesonGS~\citep{xie2024mesongs} incorporate richer rendering statistics to characterize primitive contribution. More recent methods further improve importance estimation through learned predictors~\citep{yang2026rap}, second-order parameter sensitivity~\citep{hanson2025pup}, or analytically approximated Hessian-based importance~\citep{chen2026refine}. 

These methods substantially improve Gaussian importance estimation from different perspectives. While rendering participation provides a useful indication of how much a primitive contributes to the current image formation process, for pruning, a more direct quantity is the rendering distortion caused when the primitive disappears entirely. A Gaussian may participate strongly in rendering yet cause little distortion when removed if its contribution is compensated by the content revealed behind it. We therefore view Gaussian importance from the consequence of disappearance: a primitive is important if its removal causes substantial rendering degradation, and redundant if it can vanish with little visual impact. This perspective further raises a key question: \emph{how should the disappearance of a Gaussian be represented in its parameter space?}

\begin{wrapfigure}[13]{r}{0.45\textwidth}
\vspace{-6pt}
\centering
\includegraphics[width=\linewidth]{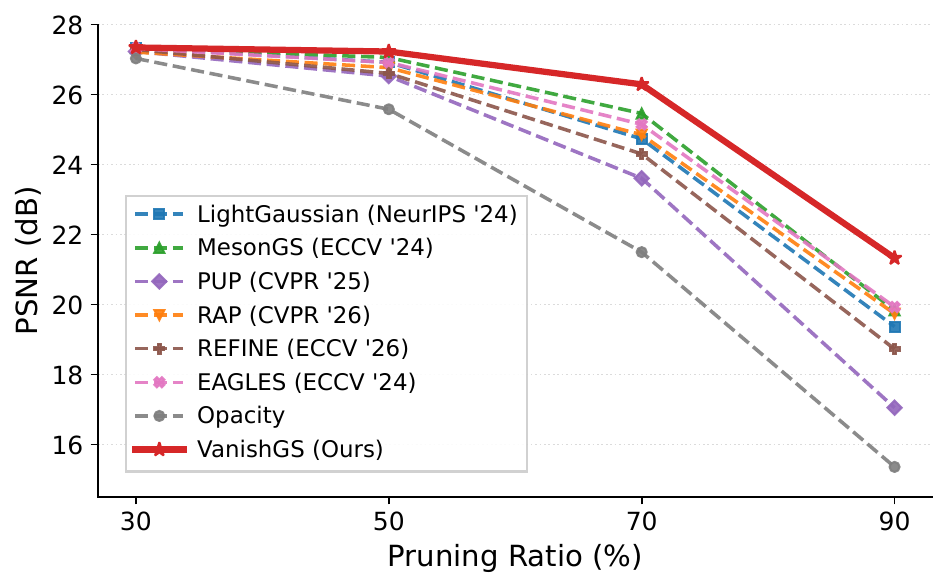}\vspace{-0.35cm}
\caption{Rendering Quality under different Pruning Ratios on Mip-NeRF 360.}
\label{fig:tradeoff}
\vspace{-4pt}
\end{wrapfigure}

Motivated by this view, we propose \textbf{VanishGS}, which models Gaussian disappearance through two physical paths: \emph{opacity dissolution} to suppress its radiometric presence, and \emph{geometric collapse} to eliminate its spatial support. By estimating the rendering distortion associated with these two paths and combining them into a unified score, VanishGS measures how costly it is for a Gaussian to vanish. As shown in Fig.~\ref{fig:tradeoff}, VanishGS consistently achieves higher PSNR across different pruning levels, with its advantage becoming increasingly pronounced as the pruning ratio increases.

Our main contributions are summarized as follows.

(\textbf{1}) We formulate Gaussian importance from the distortion of primitive disappearance and connect pruning importance to disappearance-inducing parameter perturbations.

(\textbf{2}) We propose a dual-path pruning metric that models Gaussian disappearance through complementary \emph{opacity dissolution} and \emph{geometric collapse}, and estimates their associated rendering distortion using an efficient Gauss--Newton approximation.

(\textbf{3}) Extensive experiments across multiple benchmarks and pruning ratios demonstrate that VanishGS preserves superior rendering quality under matched pruning budgets compared with existing 3DGS pruning methods.

\section{Related Work} \label{sec2}
\noindent \textbf{Compression of 3D Gaussian Representations.} 
Existing compression approaches mainly reduce this redundancy from three complementary perspectives.
One line of work focuses on parameter and attribute compression, exploiting statistical redundancy among Gaussian attributes through scalar or vector quantization, entropy coding, compact latent representations, and reduced spherical harmonics (SH) representations~\citep{navaneet2024compgs,niedermayr2024compressed,papantonakis2024reducing,chen2026feedforward,liu20253dgaussian}. These methods primarily reduce the storage cost of each primitive while largely preserving the original set of Gaussians. Another line introduces structured representations, such as anchors, hash grids, hierarchical contexts, and octrees, to organize spatially correlated primitives and enable parameter sharing or more effective entropy coding~\citep{chen2024hac,lu2024scaffoldgs,wang2024contextgs,ren2025octreegs,morgenstern2024compact,liu2024compgs}. Such approaches alter the representation structure to improve coding efficiency.
\RB{Mobile-GS~\citep{du2026mobile} further targets
resource-constrained devices through rendering
acceleration and model compression.}
A third direction, Gaussian compactification, reduces redundancy by directly optimizing the number and spatial distribution of primitives. This includes improved densification strategies during training, post-training primitive pruning, and Gaussian merging or aggregation~\citep{girish2024eagles,fan2024lightgaussian,xie2024mesongs,fang2024minisplatting,mallick2024taming3dgs,wang2025gaussian,zhang2024lp3dgs,bai2026plug}. 
\RB{Recent methods also explore learnable density control
during training (LeGS~\citep{ning2026legs}) and
training-free Gaussian simplification through local
merging (NanoGS~\citep{xiong2026nanogs}).}
Unlike attribute compression, reducing the number of primitives simultaneously decreases storage, memory consumption, and rasterization workload. Our work focuses on post-training Gaussian pruning, where the central problem is how to reliably estimate the importance of each primitive before removal.

\noindent \textbf{Gaussian Pruning and Importance Estimation.} 
Gaussian pruning removes primitives according to an importance score, and different methods mainly differ in how this score is calculated. A simple baseline uses opacity as the pruning criterion~\citep{kerbl20233d}. Subsequent methods incorporate information more closely related to the rendering process. EAGLES~\citep{girish2024eagles}, LightGaussian~\citep{fan2024lightgaussian}, and MesonGS~\citep{xie2024mesongs} combine Gaussian attributes with visibility, transmittance, ray intersections, geometric extent, or accumulated rendering contributions to obtain more reliable importance estimates. These methods are efficient and effective, but mainly characterize the contribution of a Gaussian under the current rendering configuration.
More recent approaches establish a closer connection between importance and rendering quality. PUP~\citep{hanson2025pup} evaluates the sensitivity of reconstruction error to Gaussian spatial parameters using a second-order approximation. RAP~\citep{yang2026rap} instead learns to predict importance from Gaussian attributes and local neighborhood statistics, avoiding expensive multi-view rendering during inference. REFINE~\citep{chen2026refine} derives a rendering-free analytical approximation of removal-induced perceptual error using rendering-aware second-order information. 
\RB{SafeguardGS~\citep{lee2026safeguardgs} adopts
pixel-level importance ranking to preserve rendering
quality under aggressive pruning.} Beyond direct pruning, GHAP~\citep{wang2025gaussian} reduces the primitive population through global Gaussian aggregation rather than independent removal.

Existing methods progressively incorporate rendering contribution, parameter sensitivity, or learned priors into Gaussian importance estimation. However, these criteria do not directly measure how the disappearance of a primitive affects the quality of the rendered image. This motivates us to characterize Gaussian importance from the perspective of the rendering distortion induced by primitive disappearance.

\section{Proposed Method}

\begin{figure}[t]
  \centering
  \includegraphics[height=5.5cm]{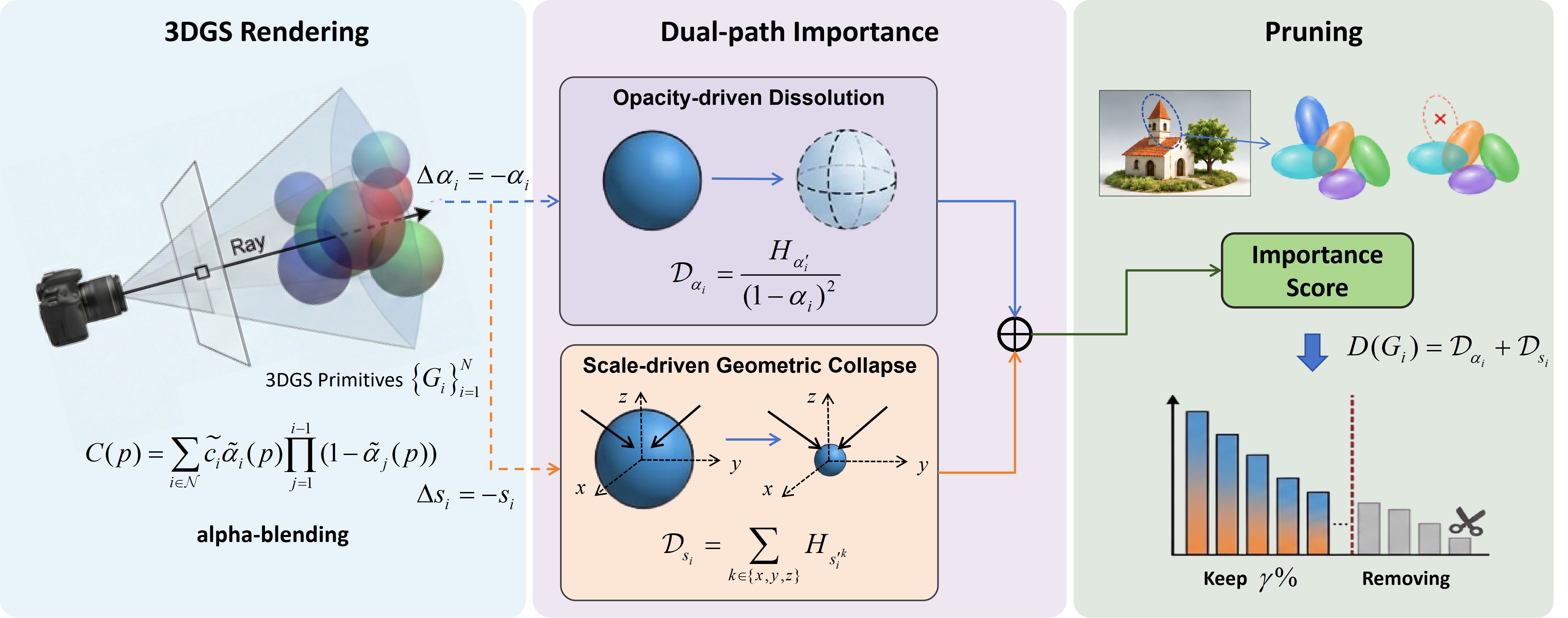}
  \caption{
 Overview of VanishGS, which models Gaussian disappearance through opacity dissolution and geometric collapse. 
}
  \label{fig2}
\end{figure}

In this section, we first formulate Gaussian importance based on the rendering distortion caused by pruning and derive an efficient approximation for evaluating this distortion (Sec.~\ref{sec3.1}). We then model pruning through two physically motivated parameter changes, \emph{opacity dissolution} and \emph{geometric collapse}, and combine their distortion estimates into a unified pruning metric (Sec.~\ref{sec3.2}). An overview of the proposed VanishGS framework is illustrated in Fig.~\ref{fig2}.

\subsection{Rethinking 3DGS Pruning via Rendering Distortion} \label{sec3.1}
A 3D scene in 3DGS is represented by a set of $N$ Gaussian primitives ${\cal G} = \left\{ {{G_i} = ({\mu _i},{s_i},{q_i},{c_i},{\alpha _i})} \right\}_{i = 1}^N$.
Each primitive is defined by its center $\mu_i \in \mathbb{R}^3$, spatial scaling $s_i \in \mathbb{R}^{3}$, rotation $q_i \in \mathbb{R}^4$, 
color SH coefficients $c_i \in \mathbb{R}^{3 \times 16}$, 
and opacity $\alpha_i \in [0,1]$.
During rendering, these primitives are projected and depth-sorted to perform alpha-blending along each pixel ray $p$, computing the final color $C(p)$ via the accumulated transmittance $T_i(p)$ \citep{kopanas2021point}, formulated as
\begin{equation}
C(p) = \sum_{i \in \mathcal{N}} \tilde{c_i} \tilde\alpha_i(p) T_i(p),  T_i(p) = \prod_{j=1}^{i-1} (1 - \tilde\alpha_j(p)),
  \label{eq:2}
\end{equation}
where $\mathcal{N}$ is the depth-sorted set of primitives overlapping pixel $p$, $\tilde{c_i}$ is the color computed via SH, 
and $\tilde{\alpha}_i(p)$ is the density evaluated in pixel $p$ multiplied by the standalone opacity $\alpha_i$.  

The effect of pruning on the rendered appearance can be quantified by

\begin{equation}
\mathcal D(\Delta\mathcal G)
=
\frac{1}{V}
\sum_{v=1}^{V}
\frac{1}{P_v}
\left\|
\mathbf c_v(\mathcal G+\Delta\mathcal G)
-
\mathbf c_v(\mathcal G)
\right\|_2^2 ,
\label{eq:3}
\end{equation}
where $\Delta\mathcal G$ denotes a parameter perturbation induced by pruning. For viewpoint $v$, $\mathbf c_v(\mathcal G)=\operatorname{vec}(C_v(\mathcal G))\in\mathbb{R}^{P_v}$ is the vectorized rendered RGB image, where $P_v=3h_vw_v$ is the number of rendered RGB values. $V$ denotes the number of available viewpoints of the scene.

When $\Delta\mathcal G$ corresponds to pruning an individual Gaussian $G_i$, $\mathcal D(\Delta\mathcal G)$ quantifies the rendering degradation caused by its removal. This naturally provides a measure of primitive importance: a larger distortion indicates a more important Gaussian, whereas a smaller distortion suggests greater redundancy and thus a better pruning candidate.

To efficiently approximate this distortion, we locally linearize the rendering function as
\begin{equation}
\mathbf c_v(\mathcal G+\Delta\mathcal G)
\approx
\mathbf c_v(\mathcal G)
+
\mathbf J_v\Delta\mathcal G,
\,
\mathbf J_v=
\frac{\partial\mathbf c_v}{\partial\mathcal G},
\label{eq:4}
\end{equation}
where $\mathbf J_v$ denotes the rendering Jacobian. 
Substituting Eq.~(\ref{eq:4}) into Eq.~(\ref{eq:3}) yields
\begin{equation}
\mathcal D(\Delta\mathcal G)
\approx
\Delta\mathcal G^{T}
\mathbf H
\Delta\mathcal G,
\label{eq:5}
\end{equation}
where
\begin{equation}
\mathbf H
=
\frac{1}{V}
\sum_{v=1}^{V}
\frac{1}{P_v}
\mathbf J_v^{T}\mathbf J_v
\label{eq:6}
\end{equation}
is the aggregated Gauss--Newton matrix~\citep{evtushenko1985numerical} over all viewpoints.

For a 3DGS model containing millions of parameters, constructing $\mathbf H$ is computationally prohibitive. We therefore estimate only its diagonal entries using randomized Rademacher projections~\citep{bekas2007estimator}. Specifically, for each viewpoint $v$, we sample a random vector $\mathbf z_{v}\in\{-1,+1\}^{P_v}$ satisfying $\mathbb E[\mathbf z_{v}\mathbf z_{v}^{T}]=\mathbf I$ and construct
\begin{equation}
\phi_{v}
=
\frac{1}{\sqrt{P_v}}
\mathbf z_{v}^{T}
\mathbf c_v(\mathcal G).
\label{eq:7}
\end{equation}
Its gradient with respect to the Gaussian parameters is
\begin{equation}
\mathbf g_{v}
= \nabla_{\mathcal G}\phi_{v}
= \frac{1}{\sqrt{P_v}}
\mathbf J_v^{T}\mathbf z_{v}.
\label{eq:8}
\end{equation}
According to the Hutchinson identity~\citep{hutchinson1989stochastic}, the element-wise squared gradient provides an unbiased estimator of the diagonal Gauss--Newton terms:
\begin{equation}
\mathbb E_{\mathbf z}
\left[
\mathbf g_{v}\odot\mathbf g_{v}
\right]
=
\frac{1}{P_v}
\operatorname{diag}
\left(
\mathbf J_v^{T}\mathbf J_v
\right).
\label{eq:9}
\end{equation}
By averaging the independent estimates over $V$ viewpoints, we obtain
\begin{equation}
\hat{\mathbf h}
=
\frac{1}{V}
\sum_{v=1}^{V}
\mathbf g_{v}\odot\mathbf g_{v},
\,
\mathbb E[\hat{\mathbf h}]
=
\operatorname{diag}(\mathbf H).
\label{eq:10}
\end{equation}
This approximation can be efficiently evaluated using standard forward and backward rendering operations, without constructing the rendering Jacobian or the full Gauss--Newton matrix. We next construct parameter perturbations that are physically aligned with Gaussian pruning, as detailed in Sec.~\ref{sec3.2}.


\subsection{Dual-path Pruning Metric} \label{sec3.2}

We model pruning through two physically motivated parameter changes: \emph{opacity dissolution} and \emph{geometric collapse}.

\noindent\textbf{Opacity-driven Dissolution.} This path simulates removal by making the Gaussian \textit{completely} transparent. We keep the geometry and color unchanged and apply a perturbation $\Delta \alpha_i = -\alpha_i$. 
The corresponding rendering distortion is derived as:
\begin{equation}
\mathcal{D}_{\alpha_i} \approx H_{\alpha_i} (\Delta {\alpha}_i)^2 =  H_{\alpha_i} {\alpha_i}^2,
  \label{eq:opacity_physical}
\end{equation}
where $H_{\alpha_i}$ denotes the diagonal Gauss--Newton term associated with opacity $\alpha_i$.
In 3DGS, opacity is optimized through an unconstrained latent variable $\alpha_i'\in\mathbb{R}$, with
$\alpha_i = \frac{1}{1 + \exp({-\alpha_i'})}$.
Applying the chain rule to the rendering Jacobian gives
\begin{equation}
H_{\alpha_i'}
=
\left(
\frac{\partial\alpha_i}{\partial\alpha_i'}
\right)^2
H_{\alpha_i}.
\label{eq:opacity_relation}
\end{equation}
Since
$\frac{\partial\alpha_i}{\partial\alpha_i'}
=
\alpha_i(1-\alpha_i)$,
we have
\begin{equation}
H_{\alpha_i}
=
\frac{H_{\alpha_i'}}
{\alpha_i^2(1-\alpha_i)^2}.
\label{eq:opacity_transform}
\end{equation}
Substituting Eq.~(\ref{eq:opacity_transform}) into Eq.~(\ref{eq:opacity_physical}) yields
\begin{equation}
\mathcal D_{\alpha_i}
\approx
\frac{H_{\alpha_i'}}
{(1-\alpha_i)^2}.
\label{eq:opacity_cost}
\end{equation}
This term estimates the rendering distortion induced when pruning $G_i$ through opacity dissolution.

\noindent\textbf{Scale-driven Geometric Collapse.} 
The second path simulates Gaussian removal by collapsing its spatial support while retaining its opacity. For each principal axis $k\in\{x,y,z\}$, we apply
$\Delta s_i^k=-s_i^k$. The corresponding rendering distortion is approximated as

\begin{equation}
\mathcal D_{s_i}
\approx
\sum_{k\in\{x,y,z\}}
H_{s_i^k}
(\Delta s_i^k)^2
=
\sum_{k\in\{x,y,z\}}
H_{s_i^k}
(s_i^k)^2,
\label{eq:scale_physical}
\end{equation}

where $H_{s_i^k}$ denotes the diagonal Gauss--Newton term associated with the physical scale along axis $k$. 
\RB{Following the diagonal approximation in Eqs.~(8)--(9),
we aggregate the sensitivities along the three scale axes
while neglecting cross-axis interactions.
A comparison with an alternative estimator that retains
these interactions is provided in the Appendix.}

3DGS parameterizes scale using the latent log-scale variable
$s_i^{\prime k}$ through $s_i^k=\exp(s_i^{\prime k})$.
Applying the chain rule to the rendering Jacobian gives
\begin{equation}
H_{s_i^{\prime k}}
=
\left(
\frac{\partial s_i^k}
{\partial s_i^{\prime k}}
\right)^2
H_{s_i^k}
=
(s_i^k)^2H_{s_i^k}.
\label{eq:scale_relation}
\end{equation}
Therefore, Eq.~(\ref{eq:scale_physical}) simplifies to
\begin{equation}
\mathcal D_{s_i}
\approx
\sum_{k\in\{x,y,z\}}
H_{s_i^{\prime k}}.
\label{eq:scale_cost}
\end{equation}

Thus, this term estimates the rendering distortion induced when pruning $G_i$ through geometric collapse.

\noindent\textbf{Unified Dual-path Primitive Importance.}
Opacity dissolution and geometric collapse capture two complementary ways in which a Gaussian can cease contributing to rendering. We therefore combine their distortion estimates into a unified importance score:
\begin{equation}
D(G_i) = \mathcal D_{\alpha_i}
+ \mathcal D_{s_i}
= \frac{H_{\alpha_i'}}
{(1-\alpha_i)^2} + \sum_{k\in\{x,y,z\}}
H_{s_i^{\prime k}}.
\label{eq:dual_path_cost}
\end{equation}

\RB{Both paths are evaluated using the same Gauss--Newton
rendering-distortion measure. Their additive combination
can be interpreted as the trace of an appropriately
rescaled Gauss--Newton submatrix, aggregating complementary
rendering sensitivities into a unified importance score
without additional weight tuning.}
A larger $D(G_i)$ indicates that suppressing the Gaussian through these pruning-aligned parameter changes is expected to induce greater rendering distortion. Given a target pruning ratio $\gamma$, we rank all Gaussians according to $D(G_i)$ and remove the lowest-scoring $\gamma$ fraction.

\section{Experiments}
\subsection{Experiment Settings} \label{sec4.1}
\textbf{Datasets.} We evaluated our method on the same challenging real-world scenes as 3DGS. We used all nine scenes from the Mip-NeRF 360 dataset \citep{barron2022mipnerf360}, which contains five outdoor and four indoor scenes. Additionally, two outdoor scenes, \texttt{truck} and \texttt{train}, were taken from the Tanks \& Temples dataset \citep{knapitsch2017tanks}, and two indoor scenes, \texttt{drjohnson} and \texttt{playroom}, were taken from the Deep Blending dataset \citep{hedman2018deep}. For consistency, we used the COLMAP camera poses \RB{and pretrained models} provided by the original 3DGS \citep{kerbl20233d}.

\noindent\textbf{Implementation Details.}
Our VanishGS is a plug-and-play, post-pruning pipeline that can be seamlessly applied to any pre-trained 3DGS model. To highlight the effectiveness of the evaluation metric itself, unless otherwise specified, our comparisons regarding pruning effects were conducted under a \textit{zero-shot} condition. That is, after removing primitives based on the algorithm, strictly no subsequent fine-tuning rendering optimization was performed. \RB{For importance estimation, we use all available training views with one independent Rademacher projection per view.}

\noindent\textbf{Baseline Methods.}  We compared our VanishGS with seven representative and state-of-the-art 3DGS pruning methods, including Opacity \citep{kerbl20233d},
EAGLES \citep{girish2024eagles}, LightGaussian \citep{fan2024lightgaussian}, MesonGS \citep{xie2024mesongs}, PUP \citep{hanson2025pup}, RAP \citep{yang2026rap} and REFINE \citep{chen2026refine}.\par

\subsection{Experimental Results} \label{sec4.2}

\begin{table*}[t]
    \centering
    \caption{
    Bjontegaard delta comparisons of VanishGS against different pruning baselines.
    }\vspace{-0.3cm}
    \label{tab:bd_metrics}

    \small
    \setlength{\tabcolsep}{5pt}
    \renewcommand{\arraystretch}{1.15}

    \begin{adjustbox}{max width= 0.9 \textwidth}
    \begin{tabular}{l|cc|cc|cc}
        \toprule
        \multicolumn{1}{c|}{
            \multirow{2}{*}{
                \makecell[c]{\textbf{VanishGS (Ours)}\\vs. Baseline}
            }
        }
        & \multicolumn{2}{c|}{
            \makecell{Mip-NeRF 360\\
            \citep{barron2022mipnerf360}}
        }
        & \multicolumn{2}{c|}{
            \makecell{Deep Blending\\
            \citep{hedman2018deep}}
        }
        & \multicolumn{2}{c}{
            \makecell{Tanks \& Temples\\
            \citep{knapitsch2017tanks}}
        } \\

        \cmidrule(lr){2-3}
        \cmidrule(lr){4-5}
        \cmidrule(lr){6-7}

        &
        \makecell{BD-Rate\\(\%) $\downarrow$}
        & \makecell{BD-PSNR\\(dB) $\uparrow$}
        & \makecell{BD-Rate\\(\%) $\downarrow$}
        & \makecell{BD-PSNR\\(dB) $\uparrow$}
        & \makecell{BD-Rate\\(\%) $\downarrow$}
        & \makecell{BD-PSNR\\(dB) $\uparrow$} \\

        \midrule

        vs. LightGaussian~\citep{fan2024lightgaussian}~[NeurIPS]
        & -36.200 & 1.410
        & -36.862 & 0.865
        & -40.918 & 1.148 \\

        vs. MesonGS~\citep{xie2024mesongs}~[ECCV]
        & -24.895 & 0.854
        & -27.717 & 0.626
        & -38.976 & 1.003 \\

        vs. PUP~\citep{hanson2025pup}~[CVPR]
        & -48.751 & 2.643
        & -35.846 & 1.109
        & -68.900 & 4.061 \\

        vs. RAP~\citep{yang2026rap}~[CVPR]
        & -35.184 & 1.287
        & -25.656 & 0.515
        & -38.555 & 0.939 \\

        vs. REFINE~\citep{chen2026refine}~[ECCV]
        & -45.654 & 2.087
        & -47.461 & 1.445
        & -54.572 & 2.018 \\

        vs. EAGLES~\citep{girish2024eagles}~[ECCV]
        & -30.129 & 1.042
        & -28.157 & 0.645
        & -45.015 & 1.291 \\

        vs. Opacity~\citep{kerbl20233d}~[TOG]
        & -60.617 & 4.393
        & -62.159 & 3.578
        & -66.992 & 3.478 \\

        \bottomrule
    \end{tabular}
    \end{adjustbox}
\end{table*}

\begin{figure}[t]
  \centering
  \includegraphics[height=8.5cm]{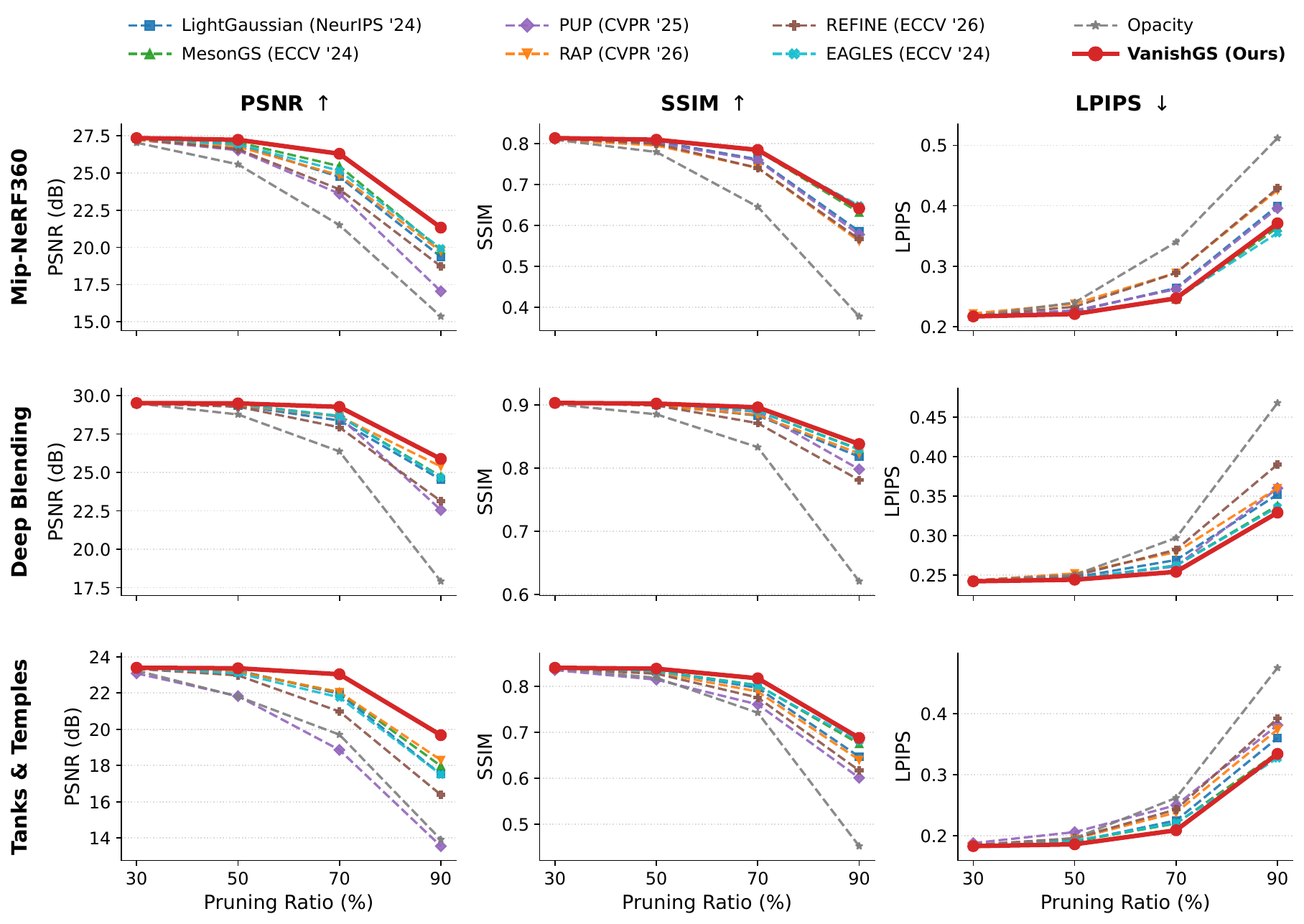} \vspace{-0.3cm}
  \caption{
Rendering quality under different pruning ratios. Detailed numerical results are provided in Table~\ref{tab:comp_quality_zeroshot} of the subsequent \textit{Appendix}.
}
  \label{fig:pruning_quality}
  \vspace{-0.5cm}
\end{figure}

\textbf{Comparisons of Rendering Fidelity.} We evaluated different methods under pruning ratios from 30\% to 90\% using PSNR, SSIM, and LPIPS~\citep{zhang2018unreasonable}. We further reported BD-Rate and BD-PSNR to assess overall performance across the full pruning range.

\begin{figure}[htbp]
  \centering
  \includegraphics[height=8.0cm]{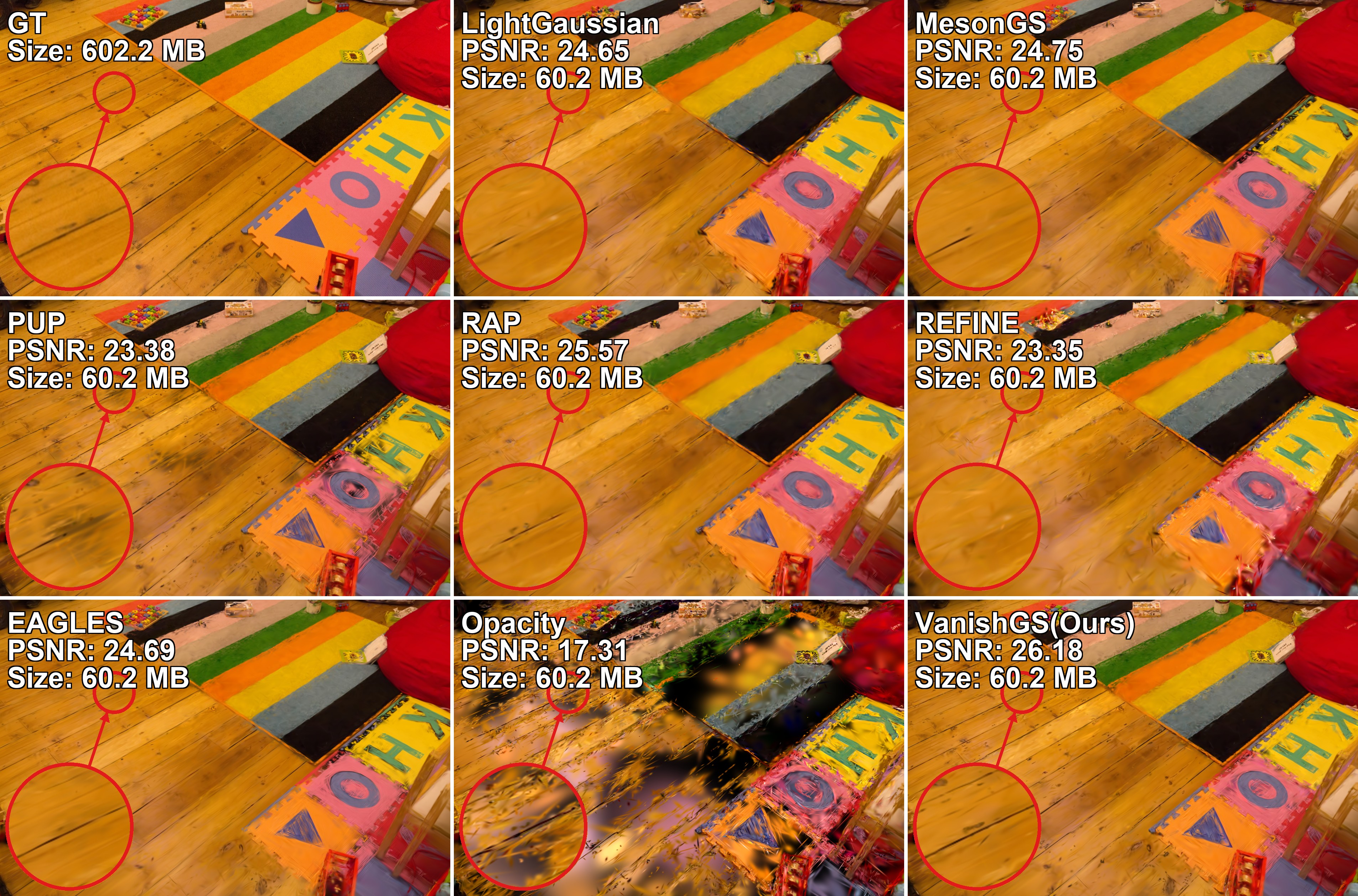}
  \caption{ Visual comparison after 90\% pruning. Zooming in for details. 
  }
  \label{fig:visual}
\end{figure}

Fig.~\ref{fig:pruning_quality} shows the quality--pruning curves on Mip-NeRF 360, Deep Blending, and Tanks \& Temples. While different methods performed similarly under mild pruning, their performance gaps widened substantially as the pruning ratio increased. VanishGS consistently exhibited a slower PSNR drop and higher SSIM and lower LPIPS at high pruning ratios, especially beyond 70\%. This suggests that our pruning criterion better identifies primitives whose removal causes large rendering distortion, thereby preserving more visually important Gaussians under a constrained budget.

\begin{table*}[h]
\centering
\setlength{\tabcolsep}{4pt}
\renewcommand{\arraystretch}{1.05}
\caption{
Quantitative comparison of different pruning methods with fine-tuning.
The best and second-best results are highlighted in
\textcolor{bestred}{red} and \textcolor{secondblue}{blue}, respectively.
}
\label{tab:comp_quality_finetune}
\vspace{-0.3cm}
\begin{adjustbox}{max width= 0.9 \textwidth}
\begin{tabular}{c|l|ccc|ccc|ccc}
\toprule
& &
\multicolumn{3}{c|}{{Ratio = 0.5}} &
\multicolumn{3}{c|}{{Ratio = 0.7}} &
\multicolumn{3}{c}{{Ratio = 0.9}} \\

{Dataset} &
{Method} &
PSNR$\uparrow$ & SSIM$\uparrow$ & LPIPS$\downarrow$ &
PSNR$\uparrow$ & SSIM$\uparrow$ & LPIPS$\downarrow$ &
PSNR$\uparrow$ & SSIM$\uparrow$ & LPIPS$\downarrow$ \\
\midrule
\multirow{8}{*}{\rotatebox{90}{\makecell{Mip-NeRF\\360}}}
& LightGaussian~[NeurIPS'24]
& \second{27.487} & \second{0.815} & \second{0.216}
& 27.266 & 0.808 & 0.230
& 25.537 & 0.739 & 0.319 \\

& MesonGS~[ECCV'24]
& \best{27.488} & \best{0.816} & \best{0.215}
& \second{27.364} & \second{0.813} & \best{0.222}
& 26.099 & \second{0.771} & \second{0.284} \\

& PUP~[CVPR'25]
& 27.461 & \second{0.815} & \second{0.216}
& 27.265 & 0.810 & 0.225
& 25.825 & 0.768 & \second{0.284} \\

& RAP~[CVPR'26]
& 27.459 & 0.813 & 0.222
& 27.236 & 0.803 & 0.244
& 25.898 & 0.738 & 0.335 \\

& REFINE~[ECCV'26]
& 27.432 & 0.814 & 0.219
& 27.094 & 0.802 & 0.243
& 25.233 & 0.731 & 0.339 \\

& EAGLES~[ECCV'24]
& 27.474 & \second{0.815} & \second{0.216}
& 27.319 & 0.812 & 0.224
& \second{26.140} & \best{0.776} & \best{0.280} \\

& Opacity~[TOG'23]
& 27.359 & 0.813 & 0.221
& 26.706 & 0.785 & 0.265
& 25.135 & 0.708 & 0.362 \\

& \textbf{VanishGS (Ours)}
& 27.481 & \best{0.816} & \best{0.215}
& \best{27.464} & \best{0.814} & \second{0.223}
& \best{26.808} & \best{0.776} & 0.286 \\

\midrule
\multirow{8}{*}{\rotatebox{90}{\makecell{Tanks \&\\Temples}}}
& LightGaussian~[NeurIPS'24]
& \second{23.637} & \best{0.845} & \second{0.181}
& 23.526 & 0.835 & 0.198
& 22.433 & 0.777 & 0.279 \\

& MesonGS~[ECCV'24]
& 23.626 & \second{0.844} & 0.182
& 23.506 & \second{0.838} & \second{0.194}
& 22.644 & \second{0.794} & \second{0.259} \\

& PUP~[CVPR'25]
& 23.467 & 0.839 & 0.187
& 23.023 & 0.825 & 0.205
& 21.464 & 0.770 & 0.275 \\

& RAP~[CVPR'26]
& \best{23.665} & 0.843 & 0.185
& \second{23.592} & 0.833 & 0.206
& \second{22.945} & 0.787 & 0.280 \\

& REFINE~[ECCV'26]
& 23.600 & 0.842 & 0.184
& 23.377 & 0.828 & 0.205
& 21.816 & 0.743 & 0.316 \\

& EAGLES~[ECCV'24]
& 23.611 & \second{0.844} & 0.183
& 23.435 & 0.836 & 0.197
& 22.447 & 0.791 & \second{0.259} \\

& Opacity~[TOG'23]
& 23.360 & 0.842 & 0.185
& 23.115 & 0.828 & 0.210
& 22.117 & 0.769 & 0.300 \\

& \textbf{VanishGS (Ours)}
& 23.630 & \best{0.845} & \best{0.180}
& \best{23.613} & \best{0.842} & \best{0.189}
& \best{23.241} & \best{0.807} & \best{0.251} \\

\midrule
\multirow{8}{*}{\rotatebox{90}{\makecell{Deep\\Blending}}}
& LightGaussian~[NeurIPS'24]
& 29.555 & \second{0.903} & \second{0.241}
& 29.508 & 0.901 & 0.250
& 28.660 & 0.882 & 0.294 \\

& MesonGS~[ECCV'24]
& 29.579 & \best{0.904} & \best{0.240}
& 29.550 & 0.903 & 0.245
& 28.939 & 0.889 & 0.278 \\

& PUP~[CVPR'25]
& 29.568 & \best{0.904} & \best{0.240}
& 29.562 & \best{0.905} & \best{0.242}
& 29.188 & \second{0.897} & \second{0.266} \\

& RAP~[CVPR'26]
& 29.566 & \second{0.903} & 0.244
& 29.561 & 0.902 & 0.254
& \second{29.198} & 0.891 & 0.289 \\

& REFINE~[ECCV'26]
& 29.546 & \second{0.903} & 0.242
& 29.517 & 0.901 & 0.252
& 27.923 & 0.865 & 0.323 \\

& EAGLES~[ECCV'24]
& \second{29.581} & \best{0.904} & \best{0.240}
& \second{29.563} & \second{0.904} & \second{0.244}
& 28.996 & 0.891 & 0.276 \\

& Opacity~[TOG'23]
& \best{29.584} & \second{0.903} & 0.243
& 29.508 & 0.900 & 0.254
& 28.843 & 0.888 & 0.286 \\

& \textbf{VanishGS (Ours)}
& 29.549 & \second{0.903} & \best{0.240}
& \best{29.582} & \best{0.905} & \best{0.242}
& \best{29.487} & \best{0.902} & \best{0.261} \\

\bottomrule
\end{tabular}
\end{adjustbox}

\end{table*}

Table~\ref{tab:bd_metrics} further summarizes the overall quality--model size trade-off. VanishGS achieved negative BD-Rate and positive BD-PSNR against all baselines. Averaged over the three datasets, it reduced BD-Rate by 30.53\%, 33.13\%, 34.43\%, and 37.99\% over MesonGS, RAP, EAGLES, and LightGaussian, respectively, with corresponding BD-PSNR gains of 0.83, 0.91, 0.99, and 1.14 dB. Across all comparisons, the BD-Rate reduction reached up to 68.90\%, while the BD-PSNR gain reached 4.39 dB, demonstrating a consistent quality advantage across different model sizes. Fig.~\ref{fig:visual} provides visual comparisons under 90\% pruning.

\textbf{Comparisons with Fine-tuning.} Since post-pruning fine-tuning is often used to recover rendering quality, we further evaluated all pruning methods under the same 5k fine-tuning schedule to ensure a fair comparison. Table~\ref{tab:comp_quality_finetune} reports the results. At a moderate pruning ratio of 0.5, most methods achieved comparable reconstruction quality, suggesting that fine-tuning can largely compensate for pruning distortion when sufficient Gaussian redundancy remains. 
As the pruning ratio increased, however, the impact of the initial pruning decision became more pronounced. At a ratio of 0.7, VanishGS achieved the highest PSNR on all three datasets. Under the more aggressive ratio of 0.9, it outperformed the strongest baseline by 0.668 dB, 0.289 dB, and 0.296 dB on Mip-NeRF 360, Deep Blending, and Tanks \& Temples, respectively, while maintaining competitive or superior SSIM and LPIPS. These results show that VanishGS maintained consistent advantages before and after fine-tuning, particularly under aggressive pruning, demonstrating the robustness of its pruning strategy under post-pruning optimization.

\textbf{Comparisons of Running Time and Rendering Speed.} We further compared the pruning time and rendering speed of different methods at a 90\% pruning ratio on Mip-NeRF 360. 
\begin{wraptable}{r}{0.45\textwidth}
  \vspace{-10pt}
  \centering 
  \caption{
  Pruning time and rendering speed on Mip-NeRF 360
  at a 90\% pruning ratio.
  }
  \vspace{-0.3cm}
  \label{tab:pruning_time}

  {\scriptsize
  \setlength{\tabcolsep}{4pt}
  \begin{adjustbox}{max width=\linewidth}
  \begin{tabular}{l|ccc}
  \toprule
  {Method} &
  {PSNR $\uparrow$} &
  {Time (s) $\downarrow$} &
  {FPS $\uparrow$} \\
  \midrule

  LightGaussian
  & 19.372 & 22.68 & 386.57 \\

  MesonGS
  & 19.835 & 21.17 & 358.19 \\

  PUP
  & 17.054 & 42.42 & 399.40 \\

  RAP
  & 19.739 & 11.99 & 459.20 \\

  REFINE
  & 18.731 & 0.01 & 410.35 \\

  EAGLES
  & 19.930 & 17.53 & 348.42 \\

  Opacity
  & 15.363 & -- & 496.58 \\

  \textbf{VanishGS (Ours)}
  & 21.329 & 27.03 & 403.36 \\

  \bottomrule
  \end{tabular}
  \end{adjustbox}
  }

  \vspace{-10pt}
\end{wraptable}
As shown in Table~\ref{tab:pruning_time}, VanishGS required 27.03\,s for pruning, which was higher than lightweight heuristic methods such as REFINE, but remained lower than PUP. Importantly, the resulting pruned model achieved 403.36 FPS, outperforming several representative pruning baselines, including LightGaussian, MesonGS, PUP, and EAGLES. These results indicate that VanishGS incurred moderate additional pruning overhead for more reliable importance estimation while still preserving high rendering efficiency after pruning.

\begin{figure}[h]
    \centering

    \begin{subfigure}[t]{0.94\textwidth}
        \centering
        \includegraphics[width=\linewidth]{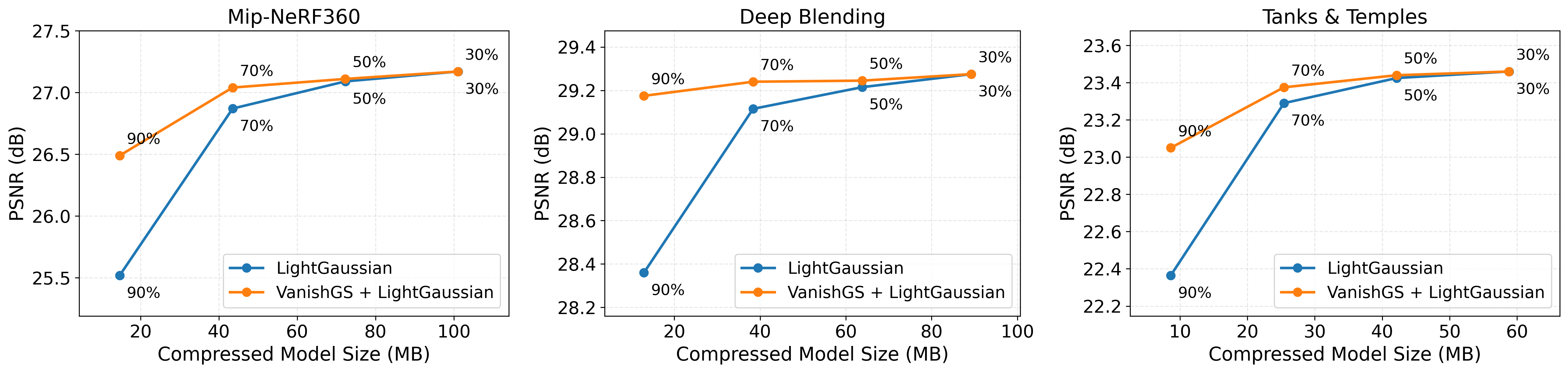}
        \caption{Integration with LightGaussian.}
        \label{fig:rd_lightgaussian}
    \end{subfigure}
    \\
    \begin{subfigure}[t]{0.94\textwidth}
        \centering
        \includegraphics[width=\linewidth]{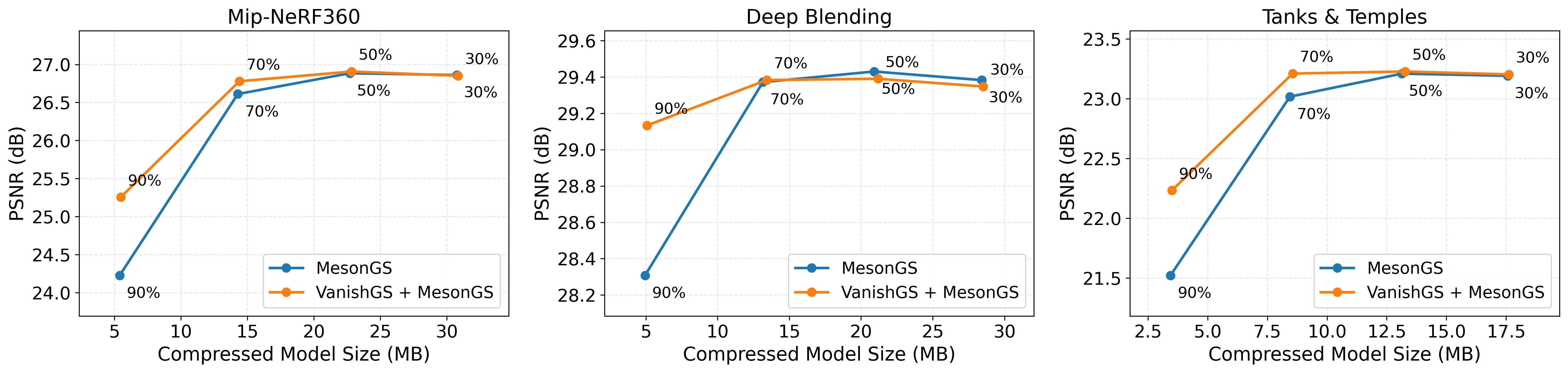}
        \caption{Integration with MesonGS.}
        \label{fig:rd_mesongs}
    \end{subfigure}

    \caption{
    Rate--distortion comparisons when replacing the native pruning criterion
    in existing compression pipelines with VanishGS. Detailed results are provided in Tables~\ref{tab:lightgaussian_integration} and~\ref{tab:mesongs_integration} of  \textit{Appendix}.
    }
    \label{fig:compression_integration}
\end{figure}

\textbf{Generality and Extensibility.}
To validate VanishGS as a plug-and-play pruning strategy, we integrated it into existing compression pipelines and a multi-round pruning framework, replacing only the original pruning module while keeping all other configurations and hyperparameters unchanged. 

\begin{wraptable}{r}{0.50\textwidth}
  \vspace{-10pt}
  \centering
  \caption{
  \RB{Comparison under two-round prune-and-fine-tuning at a 90\% pruning ratio.}
  }\vspace{-0.3cm}
  \label{tab:metric_generality}
  \resizebox{\linewidth}{!}{
  \begin{tabular}{l|l|ccc}
  \toprule
  Dataset & Method & PSNR $\uparrow$ & SSIM $\uparrow$ & LPIPS $\downarrow$ \\
  \midrule

  \multirow{2}{*}{Mip-NeRF 360}
  & PUP
  & \RB{26.57} & \RB{0.786} & \textbf{\RB{0.268}} \\
  & \textbf{VanishGS (Ours)}
  & \textbf{26.85} & \textbf{0.788} & {0.271} \\

  \midrule

  \multirow{2}{*}{Tanks \& Temples}
  & PUP
  & \RB{22.47} & \RB{0.799} & \RB{0.248} \\
  & \textbf{VanishGS (Ours)}
  & \textbf{23.30} & \textbf{0.810} & \textbf{0.242} \\

  \midrule

  \multirow{2}{*}{Deep Blending}
  & PUP
  & \RB{29.24} & \RB{0.897} & \RB{0.274} \\
  & \textbf{VanishGS (Ours)}
  & \textbf{29.41} & \textbf{0.899} & \textbf{0.267} \\

  \bottomrule
  \end{tabular}
  }
  \vspace{-10pt}
\end{wraptable}

As shown in Fig.~\ref{fig:compression_integration}, the rate--distortion curves used for the BD analysis shift upward after replacing the original pruning module with VanishGS. In particular, the VanishGS-integrated variants lie above the original LightGaussian and MesonGS pipelines across most pruning levels, indicating higher rendering quality at comparable model sizes. This advantage becomes more pronounced under aggressive pruning, especially at a 90\% pruning ratio, demonstrating that VanishGS can be effectively integrated into existing compression pipelines without modifying their remaining components.

We further evaluated VanishGS using the multi-round pruning-and-fine-tuning framework of PUP~\citep{hanson2025pup}. \RB{For a fair comparison, we reran PUP using the same official pretrained 3DGS models as VanishGS.} Following the original protocol, we sequentially pruned 80\% and 50\% of the remaining Gaussians, with fine-tuning performed after each round, resulting in an overall 90\% pruning ratio. Table~\ref{tab:metric_generality} shows that replacing the original PUP pruning strategy with VanishGS
\RB{improved PSNR by 0.28, 0.83, and 0.17 dB on Mip-NeRF 360, Tanks \& Temples, and Deep Blending, respectively, while achieving higher SSIM across all three datasets and lower LPIPS on Tanks \& Temples and Deep Blending.} These results demonstrate that VanishGS remains effective beyond one-shot pruning and generalizes well to iterative pruning settings.

\begin{wrapfigure}{r}{0.5\textwidth}
  \vspace{-10pt}
  \centering

  \begin{minipage}{0.96\linewidth}
    \centering
    \captionof{table}{
    Ablation of VanishGS on Mip-NeRF 360 at a 90\% pruning ratio.
    }\vspace{-0.3cm}
    \label{tab:ablation_dualpath}

    \setlength{\tabcolsep}{7pt}
    \renewcommand{\arraystretch}{1.05}
    \footnotesize

    \begin{adjustbox}{max width=\linewidth}
      \begin{tabular}{l|ccc}
      \toprule
      Variant &
      PSNR$\uparrow$ &
      SSIM$\uparrow$ &
      LPIPS$\downarrow$ \\
      \midrule

      w/o scale
      & 20.338 & 0.631 & 0.379 \\

      w/o opacity
      & 21.235 & 0.635 & 0.375 \\

      \textbf{VanishGS (Ours)}
      & \textbf{21.329} & \textbf{0.642} & \textbf{0.371} \\

      \bottomrule
      \end{tabular}
    \end{adjustbox}
  \end{minipage}

  \vspace{6pt}

  \begin{minipage}{0.90\linewidth}
    \centering
    \includegraphics[width=\linewidth]{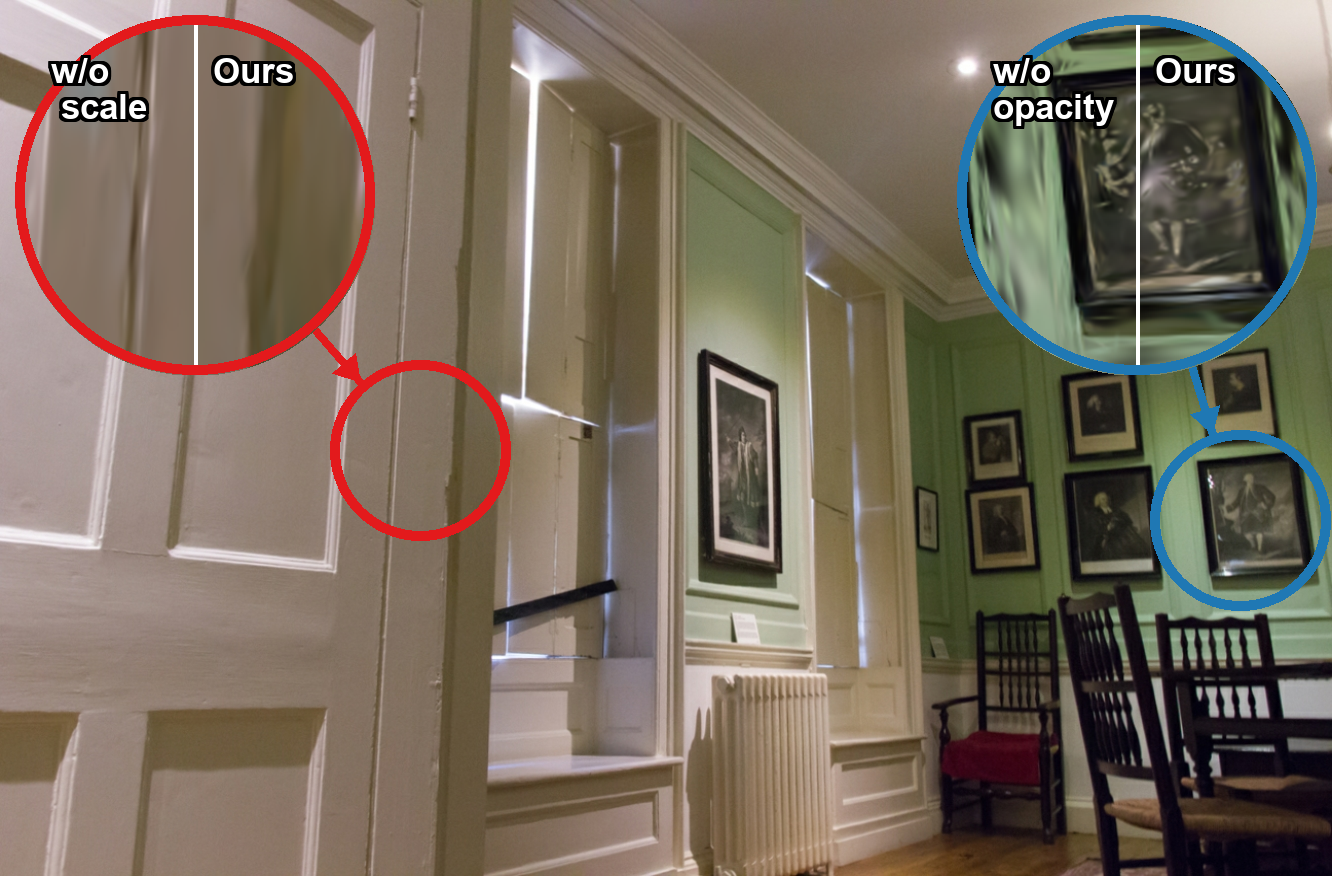}
    \captionof{figure}{
Visual results of the ablation study.
\RB{Additional visual comparisons are provided in
Fig.~\ref{fig:ablation_sup} of the subsequent
\textit{Appendix}.}
}
    \label{fig:ablation}
  \end{minipage}

  \vspace{-8pt}
\end{wrapfigure}

\textbf{Ablation Study.}
To analyze the effectiveness of the proposed dual-path design, Table~\ref{tab:ablation_dualpath} and Fig.~\ref{fig:ablation} examine the contribution of each pruning path on Mip-NeRF 360 under a 90\% pruning ratio. Removing the scale-based geometric path led to the largest performance degradation, with PSNR decreasing from 21.329 to 20.338 dB, indicating that geometric collapse provides a strong cue for identifying redundant Gaussians. Using the geometric path alone (w/o opacity) already achieved competitive performance, but remained inferior to the full model across all three metrics. Incorporating the opacity path further improved PSNR by 0.094 dB and SSIM by 0.007, while reducing LPIPS from 0.375 to 0.371. \RB{These results suggest that the benefit of the dual-path design goes beyond reducing pixel-wise reconstruction error, helping better preserve image structure and perceptual quality.} The visual comparisons in Fig.~\ref{fig:ablation} are also consistent with these quantitative trends, further supporting the effectiveness of combining both pruning paths. Overall, these results show that the two paths capture complementary aspects of pruning-induced degradation, with geometric collapse providing the primary signal and opacity dissolution offering additional cues for more reliable importance estimation.

\section{conclusion}

In this work, we presented VanishGS, a post-pruning framework that estimates Gaussian importance by the rendering distortion induced by its disappearance. VanishGS models Gaussian removal through two disappearance paths, \emph{opacity dissolution} and \emph{geometric collapse}, and estimates the resulting directional distortion using a Gauss--Newton matrix. To enable efficient evaluation, we further approximate the required diagonal entries through randomized projections.
Extensive experiments across multiple benchmarks and pruning ratios demonstrated that VanishGS preserved higher rendering quality, with more pronounced advantages under aggressive pruning. Moreover, VanishGS can be integrated into existing post compression pipelines, demonstrating its generality as a plug-and-play pruning strategy. \RB{Despite its effectiveness, VanishGS still relies on local diagonal Gauss--Newton approximations, with geometric collapse modeled through a local
sensitivity proxy. Future work may explore more accurate geometric sensitivity estimation, structured distortion modeling, and adaptive dual-path fusion strategies.} Overall, these results highlight the importance of \RB{aligning Gaussian importance estimation with removal-induced rendering distortion}.

\subsubsection*{Acknowledgments}
This work was supported in part by the National Natural Science Foundation of China under Grant 62422118, and in part by the Hong Kong Research Grants Council under Grants N\_CityU1114/25 and 11219324.

\subsection*{Reproducibility Statement}

We provide detailed descriptions of the proposed method
and pruning procedure in Secs.~\ref{sec3.1} and
~\ref{sec3.2}, and report the experimental settings
and evaluation protocols in Sec.~\ref{sec4.1}.
Complete quantitative results and additional qualitative
comparisons are provided in the Appendix.
The source code, usage instructions, and additional
visual comparisons are available on our project page.
For importance estimation, only training camera views
are used, and test views are not involved in the
pruning process.

\subsection*{AI Use Statement}

In this work, we used generative AI tools to assist with language polishing, grammatical correction, manuscript organization, and LaTeX formatting. We also used generative AI tools to review the presentation of experimental results, plotting code, and illustrative figures for clarity and consistency. All AI-assisted suggestions were manually reviewed and revised by the authors before being incorporated into the manuscript. The proposed method, mathematical formulation, experimental implementation, experimental results, and scientific conclusions were developed and validated by the authors. We take full responsibility for the final content of this work, including all text, claims, code, figures, and experimental results.

\subsection*{Ethics Statement}

This work focuses on efficient pruning for 3D Gaussian Splatting and does not involve human-subject studies, collection of personally identifiable information, or the release of new sensitive data. All experiments were conducted using publicly available benchmark datasets and established evaluation protocols. VanishGS is designed as a model pruning and compression technique and does not introduce additional mechanisms for acquiring or inferring sensitive information. Nevertheless, like other 3D reconstruction and novel-view synthesis techniques, the underlying representations may inherit general concerns related to privacy, unauthorized scene reconstruction, or misuse of captured visual data. These considerations are not specific to the proposed pruning method, but should be taken into account when deploying 3D reconstruction systems in real-world applications. We are not aware of additional ethical risks introduced specifically by VanishGS.

{
\small 
\bibliographystyle{iclr2027_conference} 
\bibliography{reference}
}

\newpage

\appendix

\section{Appendix} 
\label{sec:Appendix}

\setcounter{figure}{0}
\setcounter{table}{0}
\setcounter{equation}{0}

\renewcommand{\thefigure}{A\arabic{figure}}
\renewcommand{\thetable}{A\arabic{table}}
\renewcommand{\theequation}{A\arabic{equation}}

\providecommand{\theHequation}{}
\renewcommand{\theHequation}{appendix.\arabic{equation}}


\noindent\RB{\textbf{Sensitivity to Dual-path Weights.}}
\RB{To investigate the effect of different weight assignments
on the dual-path importance score, we evaluated VanishGS
by varying the relative contributions of opacity dissolution
and geometric collapse. Specifically, we define a weighted
importance score as}
\begin{equation}
\RB{
D_{\lambda}(G_i)
=
\lambda \mathcal D_{\alpha_i}
+
(1-\lambda)\mathcal D_{s_i},
}
\label{eq:weighted_dual_path}
\end{equation}
\RB{where $\lambda$ controls the contribution of the opacity
path. We evaluated different weight combinations on
Mip-NeRF 360 at a 90\% pruning ratio without
post-pruning fine-tuning.}

\begin{wraptable}{r}{0.44\textwidth}
  \vspace{-10pt}
  \centering
  \caption{
\RB{Results with different weights on Mip-NeRF 360
at a 90\% pruning ratio.}
  }
  \vspace{-0.3cm}
  \label{tab:weight_sensitivity}

  \resizebox{\linewidth}{!}{
  \begin{tabular}{cc|ccc}
  \toprule
  \RB{Opacity} & \RB{Scale} &
  \RB{PSNR$\uparrow$} &
  \RB{SSIM$\uparrow$} &
  \RB{LPIPS$\downarrow$} \\
  \midrule

  \RB{\textbf{0.5}} & \RB{\textbf{0.5}}
  & \RB{\textbf{21.329}} & \RB{0.642} & \RB{0.371} \\

  \RB{0.2} & \RB{0.8}
  & \RB{21.283} & \RB{0.637} & \RB{0.373} \\

  \RB{0.8} & \RB{0.2}
  & \RB{21.232} & \RB{\textbf{0.644}}
  & \RB{\textbf{0.370}} \\

  \RB{0.3} & \RB{0.7}
  & \RB{21.303} & \RB{0.639} & \RB{0.372} \\

  \RB{0.7} & \RB{0.3}
  & \RB{21.299} & \RB{\textbf{0.644}}
  & \RB{\textbf{0.370}} \\

  \RB{0.4} & \RB{0.6}
  & \RB{21.324} & \RB{0.640} & \RB{0.372} \\

  \RB{0.6} & \RB{0.4}
  & \RB{21.325} & \RB{0.643}
  & \RB{\textbf{0.370}} \\

  \RB{0.0} & \RB{1.0}
  & \RB{21.235} & \RB{0.635} & \RB{0.375} \\

  \RB{1.0} & \RB{0.0}
  & \RB{20.338} & \RB{0.631} & \RB{0.379} \\

  \bottomrule
  \end{tabular}
  }
  \vspace{-10pt}
\end{wraptable}

\RB{
As shown in Table~\ref{tab:weight_sensitivity},
combining both paths generally improves PSNR and
consistently achieves higher SSIM and lower LPIPS
than either single-path variant.
Under practical approximations, the two disappearance
paths provide complementary rendering sensitivities,
reducing reliance on a single importance estimate.
For instance, Gaussians with similar opacity-based
distortion estimates may exhibit different scale
sensitivities, allowing the combined score to better
distinguish their relative importance.
Moreover, different non-zero weight combinations
exhibit only minor performance variations,
indicating that the dual-path design is robust
to weight assignments.
Equal weighting achieves the highest PSNR of 21.329 dB
with competitive SSIM and LPIPS, supporting its use
as a simple and effective combination strategy
without dataset-specific weight tuning.
}

%

\noindent\RB{\textbf{Effect of Cross-scale Interactions.}}
\RB{
To investigate the influence of cross-scale interactions
on importance estimation, we compared the original diagonal
Gauss--Newton estimator (VanishGS\_diag) with a joint
variant (VanishGS\_joint) that retains the interactions
among the three scale dimensions.
Specifically, the diagonal estimator aggregates the squared
gradients of individual scale parameters, whereas the joint
estimator computes the squared sum of their gradients,
thereby incorporating cross-scale terms.
Both variants use the same random-projection gradients
and were evaluated on three benchmark datasets at a
90\% pruning ratio without post-pruning fine-tuning.
}

\begin{wraptable}{r}{0.60\textwidth}
  \vspace{-10pt}
  \centering
  \caption{
  \RB{Results with diagonal and joint scale estimators
  at a 90\% pruning ratio.}
  }
  \vspace{-0.3cm}
  \label{tab:cross_scale_comparison}

  \resizebox{\linewidth}{!}{
  \begin{tabular}{l|l|ccc}
  \toprule
  \RB{Dataset} & \RB{Method} &
  \RB{PSNR$\uparrow$} &
  \RB{SSIM$\uparrow$} &
  \RB{LPIPS$\downarrow$} \\
  \midrule

  \multirow{2}{*}{\RB{Mip-NeRF 360}}
  & \RB{VanishGS\_joint}
  & \RB{21.011} & \RB{\textbf{0.649}}
  & \RB{\textbf{0.367}} \\
  & \RB{VanishGS\_diag}
  & \RB{\textbf{21.329}} & \RB{0.642}
  & \RB{0.371} \\

  \midrule

  \multirow{2}{*}{\RB{Tanks \& Temples}}
  & \RB{VanishGS\_joint}
  & \RB{19.220} & \RB{\textbf{0.690}}
  & \RB{\textbf{0.329}} \\
  & \RB{VanishGS\_diag}
  & \RB{\textbf{19.673}} & \RB{0.688}
  & \RB{0.334} \\

  \midrule

  \multirow{2}{*}{\RB{Deep Blending}}
  & \RB{VanishGS\_joint}
  & \RB{\textbf{25.937}} & \RB{\textbf{0.838}}
  & \RB{\textbf{0.329}} \\
  & \RB{VanishGS\_diag}
  & \RB{25.880} & \RB{\textbf{0.838}}
  & \RB{\textbf{0.329}} \\

  \bottomrule
  \end{tabular}
  }
  \vspace{-10pt}
\end{wraptable}

\RB{
As shown in Table~\ref{tab:cross_scale_comparison},
both estimators achieve comparable overall rendering quality
across the three datasets. The diagonal estimator achieves
higher PSNR on Mip-NeRF 360 and Tanks \& Temples, with
improvements of 0.318 dB and 0.453 dB, respectively.
In contrast, the joint estimator achieves a slight PSNR
improvement of 0.057 dB on Deep Blending, together with
modest SSIM and LPIPS gains on some datasets.
These results support the practical reasonableness
of the diagonal approximation for estimating
scale-based rendering sensitivity.
}


\noindent\RB{\textbf{Correlation with Measured Removal Distortion.}}
\RB{
To evaluate the agreement between estimated Gaussian importance
and actual removal-induced rendering distortion, we conducted
a controlled experiment across all 13 scenes.
For each scene, we selected 100 visible Gaussians from the first
training view and removed them individually from the original model.
We measured the rendering distortion caused by each removal
using mean squared error (MSE), and computed the Spearman rank
correlation between the measured distortion and the importance
scores estimated by Opacity-only, Scale-only, and Dual-path.
}

\begin{table*}[h]
\centering
\caption{
\RB{Spearman rank correlation between estimated importance
and measured removal distortion across 13 scenes.
The best results are highlighted in bold.}
}
\label{tab:removal_correlation}

\vspace{-0.15cm}
\scriptsize
\setlength{\tabcolsep}{3pt}
\renewcommand{\arraystretch}{1.15}

\begin{adjustbox}{max width=\textwidth}
\begin{tabular}{l|*{9}{c}|*{2}{c}|*{2}{c}|c}
\toprule

\multirow{2}{*}{\RB{Method}} &
\multicolumn{9}{c|}{\RB{Mip-NeRF 360}} &
\multicolumn{2}{c|}{\RB{Deep Blending}} &
\multicolumn{2}{c|}{\RB{Tanks \& Temples}} &
\multirow{2}{*}{\RB{Average}} \\

\cmidrule(lr){2-10}
\cmidrule(lr){11-12}
\cmidrule(lr){13-14}

& \RB{bicycle}
& \RB{flowers}
& \RB{garden}
& \RB{stump}
& \RB{treehill}
& \RB{room}
& \RB{counter}
& \RB{kitchen}
& \RB{bonsai}
& \RB{drjohnson}
& \RB{playroom}
& \RB{truck}
& \RB{train}
& \\

\midrule

\RB{Opacity-only}
& \RB{0.911}
& \RB{0.900}
& \RB{0.818}
& \RB{0.917}
& \RB{0.919}
& \RB{0.929}
& \RB{0.939}
& \RB{0.913}
& \RB{0.862}
& \RB{0.878}
& \RB{0.906}
& \RB{0.872}
& \RB{0.933}
& \RB{0.900} \\

\RB{Scale-only}
& \RB{0.911}
& \RB{0.886}
& \RB{0.868}
& \RB{0.910}
& \RB{0.849}
& \RB{0.931}
& \RB{0.935}
& \RB{0.942}
& \RB{0.870}
& \RB{0.913}
& \RB{0.922}
& \RB{0.853}
& \RB{0.898}
& \RB{0.899} \\

\RB{\textbf{Dual-path}}
& \RB{\textbf{0.958}}
& \RB{\textbf{0.965}}
& \RB{\textbf{0.917}}
& \RB{\textbf{0.949}}
& \RB{\textbf{0.955}}
& \RB{\textbf{0.951}}
& \RB{\textbf{0.954}}
& \RB{\textbf{0.961}}
& \RB{\textbf{0.938}}
& \RB{\textbf{0.946}}
& \RB{\textbf{0.946}}
& \RB{\textbf{0.944}}
& \RB{\textbf{0.934}}
& \RB{\textbf{0.948}} \\

\bottomrule
\end{tabular}
\end{adjustbox}
\vspace{-0.1cm}
\end{table*}

\RB{
As shown in Table~\ref{tab:removal_correlation},
the Dual-path score achieves the highest Spearman rank
correlation across all 13 scenes, with an average of 0.948,
compared with 0.900 for Opacity-only and 0.899 for Scale-only.
The consistent improvements indicate that combining both
disappearance paths provides more reliable importance rankings,
showing stronger agreement with the rendering distortion
caused by actual Gaussian removal.
These results further support the effectiveness of dual-path
importance estimation, complementing the improvements observed
in zero-shot pruning, post-pruning fine-tuning, and downstream
compression experiments.
}


\noindent\RB{\textbf{Effect of Training View Sampling and Random Projections.}}
\RB{
To investigate the influence of training view sampling and
random projection counts on pruning performance, we conducted
two experiments across three benchmark datasets at a 90\%
pruning ratio without post-pruning fine-tuning.
By default, VanishGS uses all available training views with
one independent Rademacher projection per view.
We first varied the fraction of training views from 40\%
to 100\%, while maintaining one projection per view.
We then evaluated different numbers of independent
projections per view, ranging from 1 to 3, using all
training views.
}

\begin{table*}[h]
\centering
\caption{
\RB{Results with different training view fractions and
numbers of random projections at a 90\% pruning ratio.
Default configurations are highlighted in bold.}
}
\label{tab:view_probe_results}

\vspace{-0.15cm}
\scriptsize
\renewcommand{\arraystretch}{1.15}
\setlength{\tabcolsep}{2.5pt}

\begin{minipage}[t]{0.49\textwidth}
\centering
\begin{tabular*}{\linewidth}
{@{\extracolsep{\fill}}l|l|cccc@{}}
\toprule
\multicolumn{6}{c}{
\RB{\textbf{(a) Training View Fraction}}} \\
\midrule

\RB{Dataset} & \RB{Metric} &
\RB{40\%} & \RB{60\%} &
\RB{80\%} & \RB{\textbf{100\%}} \\
\midrule

\multirow{3}{*}{\RB{Mip-NeRF 360}}
& \RB{PSNR$\uparrow$}
& \RB{21.060} & \RB{21.190}
& \RB{21.260} & \RB{21.329} \\
& \RB{SSIM$\uparrow$}
& \RB{0.636} & \RB{0.639}
& \RB{0.640} & \RB{0.642} \\
& \RB{LPIPS$\downarrow$}
& \RB{0.374} & \RB{0.372}
& \RB{0.372} & \RB{0.371} \\

\midrule

\multirow{3}{*}{\RB{Deep Blending}}
& \RB{PSNR$\uparrow$}
& \RB{25.260} & \RB{25.600}
& \RB{25.790} & \RB{25.880} \\
& \RB{SSIM$\uparrow$}
& \RB{0.830} & \RB{0.835}
& \RB{0.838} & \RB{0.838} \\
& \RB{LPIPS$\downarrow$}
& \RB{0.337} & \RB{0.332}
& \RB{0.330} & \RB{0.329} \\

\midrule

\multirow{3}{*}{\RB{Tanks \& Temples}}
& \RB{PSNR$\uparrow$}
& \RB{19.450} & \RB{19.550}
& \RB{19.660} & \RB{19.673} \\
& \RB{SSIM$\uparrow$}
& \RB{0.683} & \RB{0.685}
& \RB{0.688} & \RB{0.688} \\
& \RB{LPIPS$\downarrow$}
& \RB{0.339} & \RB{0.338}
& \RB{0.336} & \RB{0.334} \\

\bottomrule
\end{tabular*}
\end{minipage}
\hfill
\begin{minipage}[t]{0.49\textwidth}
\centering
\begin{tabular*}{\linewidth}
{@{\extracolsep{\fill}}l|l|ccc@{}}
\toprule
\multicolumn{5}{c}{
\RB{\textbf{(b) Number of Random Projections}}} \\
\midrule

\RB{Dataset} & \RB{Metric} &
\RB{\textbf{1}} & \RB{2} & \RB{3} \\
\midrule

\multirow{3}{*}{\RB{Mip-NeRF 360}}
& \RB{PSNR$\uparrow$}
& \RB{21.329} & \RB{21.343} & \RB{21.339} \\
& \RB{SSIM$\uparrow$}
& \RB{0.642} & \RB{0.642} & \RB{0.642} \\
& \RB{LPIPS$\downarrow$}
& \RB{0.371} & \RB{0.371} & \RB{0.371} \\

\midrule

\multirow{3}{*}{\RB{Deep Blending}}
& \RB{PSNR$\uparrow$}
& \RB{25.880} & \RB{25.937} & \RB{25.964} \\
& \RB{SSIM$\uparrow$}
& \RB{0.838} & \RB{0.840} & \RB{0.840} \\
& \RB{LPIPS$\downarrow$}
& \RB{0.329} & \RB{0.328} & \RB{0.328} \\

\midrule

\multirow{3}{*}{\RB{Tanks \& Temples}}
& \RB{PSNR$\uparrow$}
& \RB{19.673} & \RB{19.674} & \RB{19.682} \\
& \RB{SSIM$\uparrow$}
& \RB{0.688} & \RB{0.689} & \RB{0.688} \\
& \RB{LPIPS$\downarrow$}
& \RB{0.334} & \RB{0.334} & \RB{0.334} \\

\bottomrule
\end{tabular*}
\end{minipage}

\vspace{-0.1cm}
\end{table*}

\RB{
As shown in Table~\ref{tab:view_probe_results}(a),
reducing the number of training views gradually decreases
rendering quality, while VanishGS maintains competitive
performance with fewer views.
In particular, using 80\% of the training views results
in PSNR drops of only 0.069, 0.090, and 0.013 dB
on Mip-NeRF 360, Deep Blending, and Tanks \& Temples,
respectively, indicating good robustness to view sampling.
}

\RB{
Table~\ref{tab:view_probe_results}(b) further shows
the effect of varying the number of random projections.
Increasing the number of projections from one to three
yields only marginal PSNR improvements of 0.010, 0.084,
and 0.009 dB across the three datasets, respectively,
with similarly small variations in SSIM and LPIPS.
These results indicate that a single projection per view
provides an effective trade-off between pruning performance
and computational efficiency, avoiding unnecessary
additional backward passes.
}


\textbf{Detailed Zero-shot Results.} 
Table~\ref{tab:comp_quality_zeroshot} reports the complete quantitative results of different pruning methods without fine-tuning. These results provide the detailed numerical values corresponding to the pruning-quality curves in Fig.~\ref{fig:pruning_quality} and the BD-Rate/BD-PSNR comparisons reported in Table~\ref{tab:bd_metrics} of the main paper.

\begin{table*}[!t]
\centering
\setlength{\tabcolsep}{2.5pt}
\renewcommand{\arraystretch}{1.05}

\caption{
Quantitative comparison of different pruning methods without post-pruning
fine-tuning.
The best and second-best results are highlighted in
\textcolor{bestred}{red} and \textcolor{secondblue}{blue}, respectively.
}
\label{tab:comp_quality_zeroshot}

\vspace{-0.15cm}

\scriptsize
\begin{adjustbox}{max width=\textwidth}
\begin{tabular}{c|l|ccc|ccc|ccc|ccc}
\toprule
& &
\multicolumn{3}{c|}{{Ratio = 0.3}} &
\multicolumn{3}{c|}{{Ratio = 0.5}} &
\multicolumn{3}{c|}{{Ratio = 0.7}} &
\multicolumn{3}{c}{{Ratio = 0.9}} \\

{Dataset} &
{Method} &
PSNR$\uparrow$ & SSIM$\uparrow$ & LPIPS$\downarrow$ &
PSNR$\uparrow$ & SSIM$\uparrow$ & LPIPS$\downarrow$ &
PSNR$\uparrow$ & SSIM$\uparrow$ & LPIPS$\downarrow$ &
PSNR$\uparrow$ & SSIM$\uparrow$ & LPIPS$\downarrow$ \\
\midrule

\multirow{8}{*}{\rotatebox{90}{\makecell{Mip-NeRF\\360}}}

& LightGaussian
& \second{27.333} & \best{0.814} & \best{0.217}
& 26.919 & 0.806 & 0.225
& 24.733 & 0.762 & 0.264
& 19.372 & 0.586 & 0.400 \\

& MesonGS
& 27.327 & \best{0.814} & \best{0.217}
& \second{27.057} & \second{0.809} & \second{0.222}
& \second{25.458} & \second{0.783} & \best{0.245}
& 19.835 & 0.632 & \second{0.364} \\

& PUP
& 27.231 & 0.812 & \second{0.218}
& 26.527 & 0.802 & 0.227
& 23.607 & 0.760 & 0.262
& 17.054 & 0.578 & 0.396 \\

& RAP
& 27.211 & 0.810 & 0.222
& 26.767 & 0.796 & 0.238
& 24.851 & 0.741 & 0.289
& 19.739 & 0.562 & 0.426 \\

& REFINE
& 27.286 & \second{0.813} & \second{0.218}
& 26.603 & 0.800 & 0.233
& 24.341 & 0.741 & 0.289
& 18.731 & 0.567 & 0.429 \\

& EAGLES
& 27.314 & \best{0.814} & \best{0.217}
& 26.916 & \second{0.809} & 0.223
& 25.148 & \second{0.783} & \second{0.247}
& \second{19.930} & \best{0.649} & \best{0.355} \\

& Opacity
& 27.031 & 0.810 & \second{0.218}
& 25.579 & 0.780 & 0.240
& 21.498 & 0.646 & 0.340
& 15.363 & 0.378 & 0.512 \\

& \textbf{VanishGS (Ours)}
& \best{27.344} & \best{0.814} & \best{0.217}
& \best{27.228} & \best{0.810} & \best{0.221}
& \best{26.290} & \best{0.785} & \second{0.247}
& \best{21.329} & \second{0.642} & 0.371 \\

\midrule

\multirow{8}{*}{\rotatebox{90}{\makecell{Tanks \&\\Temples}}}

& LightGaussian
& \second{23.383} & \best{0.841} & \best{0.183}
& \second{23.236} & \second{0.835} & \second{0.190}
& 21.956 & 0.797 & 0.225
& 17.514 & 0.647 & 0.360 \\

& MesonGS
& 23.379 & \best{0.841} & \second{0.184}
& 23.181 & 0.834 & 0.191
& \second{22.042} & \second{0.803} & \second{0.220}
& 17.975 & 0.675 & 0.336 \\

& PUP
& 23.083 & 0.836 & 0.188
& 21.826 & 0.815 & 0.206
& 18.858 & 0.761 & 0.250
& 13.549 & 0.601 & 0.381 \\

& RAP
& 23.375 & \best{0.841} & \second{0.184}
& 23.176 & 0.831 & 0.195
& 22.036 & 0.789 & 0.238
& \second{18.300} & 0.640 & 0.374 \\

& REFINE
& 23.329 & 0.839 & 0.185
& 22.970 & 0.828 & 0.196
& 20.977 & 0.776 & 0.243
& 16.384 & 0.617 & 0.392 \\

& EAGLES
& 23.375 & \best{0.841} & \second{0.184}
& 23.093 & 0.833 & 0.192
& 21.754 & 0.802 & 0.221
& 17.503 & \second{0.681} & \best{0.327} \\

& Opacity
& 23.238 & \second{0.840} & \best{0.183}
& 21.801 & 0.819 & 0.196
& 19.701 & 0.743 & 0.262
& 13.912 & 0.452 & 0.475 \\

& \textbf{VanishGS (Ours)}
& \best{23.390} & \best{0.841} & \best{0.183}
& \best{23.363} & \best{0.839} & \best{0.186}
& \best{23.032} & \best{0.818} & \best{0.209}
& \best{19.673} & \best{0.688} & \second{0.334} \\

\midrule

\multirow{8}{*}{\rotatebox{90}{\makecell{Deep\\Blending}}}

& LightGaussian
& 29.509 & \best{0.903} & \second{0.243}
& 29.360 & 0.900 & 0.247
& 28.379 & 0.883 & 0.269
& 24.533 & 0.818 & 0.352 \\

& MesonGS
& \best{29.526} & \best{0.903} & \best{0.242}
& 29.432 & \best{0.902} & \second{0.245}
& \second{28.676} & \second{0.890} & 0.262
& 24.742 & \second{0.830} & 0.338 \\

& PUP
& 29.512 & \best{0.903} & \best{0.242}
& 29.401 & \second{0.901} & \second{0.245}
& 28.635 & 0.889 & \second{0.261}
& 22.550 & 0.798 & 0.360 \\

& RAP
& 29.511 & \best{0.903} & \second{0.243}
& 29.368 & 0.899 & 0.252
& 28.650 & 0.884 & 0.279
& \second{25.387} & 0.823 & 0.360 \\

& REFINE
& 29.492 & \best{0.903} & \second{0.243}
& 29.278 & 0.899 & 0.249
& 27.936 & 0.871 & 0.282
& 23.136 & 0.781 & 0.390 \\

& EAGLES
& \second{29.524} & \best{0.903} & \best{0.242}
& \second{29.439} & \best{0.902} & \second{0.245}
& 28.671 & \second{0.890} & 0.262
& 24.664 & 0.829 & \second{0.336} \\

& Opacity
& 29.500 & \second{0.901} & \second{0.243}
& 28.775 & 0.885 & 0.250
& 26.370 & 0.833 & 0.297
& 17.914 & 0.621 & 0.468 \\

& \textbf{VanishGS (Ours)}
& 29.518 & \best{0.903} & \best{0.242}
& \best{29.496} & \best{0.902} & \best{0.244}
& \best{29.267} & \best{0.896} & \best{0.254}
& \best{25.880} & \best{0.838} & \best{0.329} \\

\bottomrule
\end{tabular}
\end{adjustbox}
\end{table*}

\begin{table*}[!t]
\centering
\caption{
Detailed results of integrating VanishGS into the LightGaussian compression pipeline.}
\label{tab:lightgaussian_integration}

\scriptsize
\setlength{\tabcolsep}{3.5pt}
\renewcommand{\arraystretch}{1.12}

\begin{adjustbox}{max width=\textwidth}
\begin{tabular}{c|l|cccc|cccc|cccc}
\toprule

\multirow{2}{*}{Prune} &
\multirow{2}{*}{Pruning Metric} &
\multicolumn{4}{c|}{Mip-NeRF 360} &
\multicolumn{4}{c|}{Deep Blending} &
\multicolumn{4}{c}{Tanks \& Temples} \\

\cmidrule(lr){3-6}
\cmidrule(lr){7-10}
\cmidrule(lr){11-14}

& &
Size (MB)$\downarrow$ & PSNR$\uparrow$ & SSIM$\uparrow$ & LPIPS$\downarrow$ &
Size (MB)$\downarrow$ & PSNR$\uparrow$ & SSIM$\uparrow$ & LPIPS$\downarrow$ &
Size (MB)$\downarrow$ & PSNR$\uparrow$ & SSIM$\uparrow$ & LPIPS$\downarrow$ \\

\midrule


\multirow{2}{*}{30\%}
& LightGaussian
& 101.08 & 27.167 & 0.807 & 0.229
& 89.23 & 29.274 & 0.902 & 0.250
& 58.81 & 23.464 & 0.842 & 0.186 \\

& \textbf{+ VanishGS (Ours)}
& 101.05 & 27.166 & 0.807 & 0.229
& 89.22 & 29.273 & 0.902 & 0.249
& 58.80 & 23.464 & 0.842 & 0.186 \\

\midrule


\multirow{2}{*}{50\%}
& LightGaussian
& 72.31 & 27.095 & 0.805 & 0.234
& 63.82 & 29.211 & 0.901 & 0.252
& 42.15 & 23.423 & 0.839 & 0.190 \\

& \textbf{+ VanishGS (Ours)}
& 72.28 & 27.115 & 0.806 & 0.232
& 63.81 & 29.240 & 0.901 & 0.251
& 42.14 & 23.440 & 0.840 & 0.189 \\

\midrule


\multirow{2}{*}{70\%}
& LightGaussian
& 43.50 & 26.868 & 0.797 & 0.248
& 38.37 & 29.114 & 0.897 & 0.262
& 25.43 & 23.288 & 0.829 & 0.207 \\

& \textbf{+ VanishGS (Ours)}
& 43.49 & 27.039 & 0.803 & 0.240
& 38.37 & 29.240 & 0.901 & 0.253
& 25.41 & 23.378 & 0.836 & 0.198 \\

\midrule


\multirow{2}{*}{90\%}
& LightGaussian
& 14.66 & 25.521 & 0.742 & 0.324
& 12.91 & 28.359 & 0.879 & 0.303
& 8.63 & 22.368 & 0.778 & 0.281 \\

& \textbf{+ VanishGS (Ours)}
& 14.66 & 26.493 & 0.769 & 0.297
& 12.91 & 29.176 & 0.898 & 0.270
& 8.63 & 23.046 & 0.805 & 0.253 \\

\bottomrule
\end{tabular}
\end{adjustbox}

\end{table*}

\begin{table*}[!t]
\centering
\caption{
Detailed results of integrating VanishGS into the MesonGS compression pipeline.
}
\label{tab:mesongs_integration}

\scriptsize
\setlength{\tabcolsep}{3.5pt}
\renewcommand{\arraystretch}{1.12}

\begin{adjustbox}{max width=\textwidth}
\begin{tabular}{c|l|cccc|cccc|cccc}
\toprule

\multirow{2}{*}{Prune} &
\multirow{2}{*}{Pruning Metric} &
\multicolumn{4}{c|}{Mip-NeRF 360} &
\multicolumn{4}{c|}{Deep Blending} &
\multicolumn{4}{c}{Tanks \& Temples} \\

\cmidrule(lr){3-6}
\cmidrule(lr){7-10}
\cmidrule(lr){11-14}

& &
Size (MB)$\downarrow$ & PSNR$\uparrow$ & SSIM$\uparrow$ & LPIPS$\downarrow$ &
Size (MB)$\downarrow$ & PSNR$\uparrow$ & SSIM$\uparrow$ & LPIPS$\downarrow$ &
Size (MB)$\downarrow$ & PSNR$\uparrow$ & SSIM$\uparrow$ & LPIPS$\downarrow$ \\

\midrule


\multirow{2}{*}{30\%}
& MesonGS
& 30.74 & 26.861 & 0.795 & 0.246
& 28.41 & 29.383 & 0.899 & 0.256
& 17.56 & 23.192 & 0.830 & 0.201 \\

& \textbf{+ VanishGS (Ours)}
& 30.83 & 26.851 & 0.795 & 0.246
& 28.52 & 29.348 & 0.899 & 0.256
& 17.62 & 23.204 & 0.831 & 0.201 \\

\midrule


\multirow{2}{*}{50\%}
& MesonGS
& 22.70 & 26.884 & 0.796 & 0.245
& 20.92 & 29.431 & 0.900 & 0.256
& 13.13 & 23.210 & 0.829 & 0.203 \\

& \textbf{+ VanishGS (Ours)}
& 22.83 & 26.907 & 0.796 & 0.244
& 21.20 & 29.391 & 0.898 & 0.256
& 13.27 & 23.228 & 0.831 & 0.199 \\

\midrule


\multirow{2}{*}{70\%}
& MesonGS
& 14.28 & 26.611 & 0.790 & 0.254
& 13.16 & 29.372 & 0.897 & 0.263
& 8.45 & 23.017 & 0.818 & 0.218 \\

& \textbf{+ VanishGS (Ours)}
& 14.40 & 26.779 & 0.791 & 0.254
& 13.43 & 29.384 & 0.899 & 0.258
& 8.56 & 23.211 & 0.825 & 0.209 \\

\midrule


\multirow{2}{*}{90\%}
& MesonGS
& 5.41 & 24.228 & 0.719 & 0.332
& 4.95 & 28.308 & 0.877 & 0.305
& 3.45 & 21.523 & 0.753 & 0.294 \\

& \textbf{+ VanishGS (Ours)}
& 5.48 & 25.255 & 0.733 & 0.326
& 5.09 & 29.134 & 0.891 & 0.285
& 3.50 & 22.234 & 0.767 & 0.284 \\

\bottomrule
\end{tabular}
\end{adjustbox}

\end{table*}

\noindent\textbf{Integration with Existing Compression Pipelines.}
Tables~\ref{tab:lightgaussian_integration} and~\ref{tab:mesongs_integration} report the detailed numerical results corresponding to the rate--distortion comparisons with LightGaussian and MesonGS shown in Figs.~\ref{fig:rd_lightgaussian} and~\ref{fig:rd_mesongs} of the main paper, respectively. For both pipelines, we replaced only the original primitive pruning criterion with VanishGS while keeping all subsequent recovery and compression components unchanged. All results were averaged over the scenes in each dataset.

\begin{figure}[!p]
\centering

\begin{subfigure}[t]{0.48\textwidth}
  \centering
  \includegraphics[width=\linewidth]
  {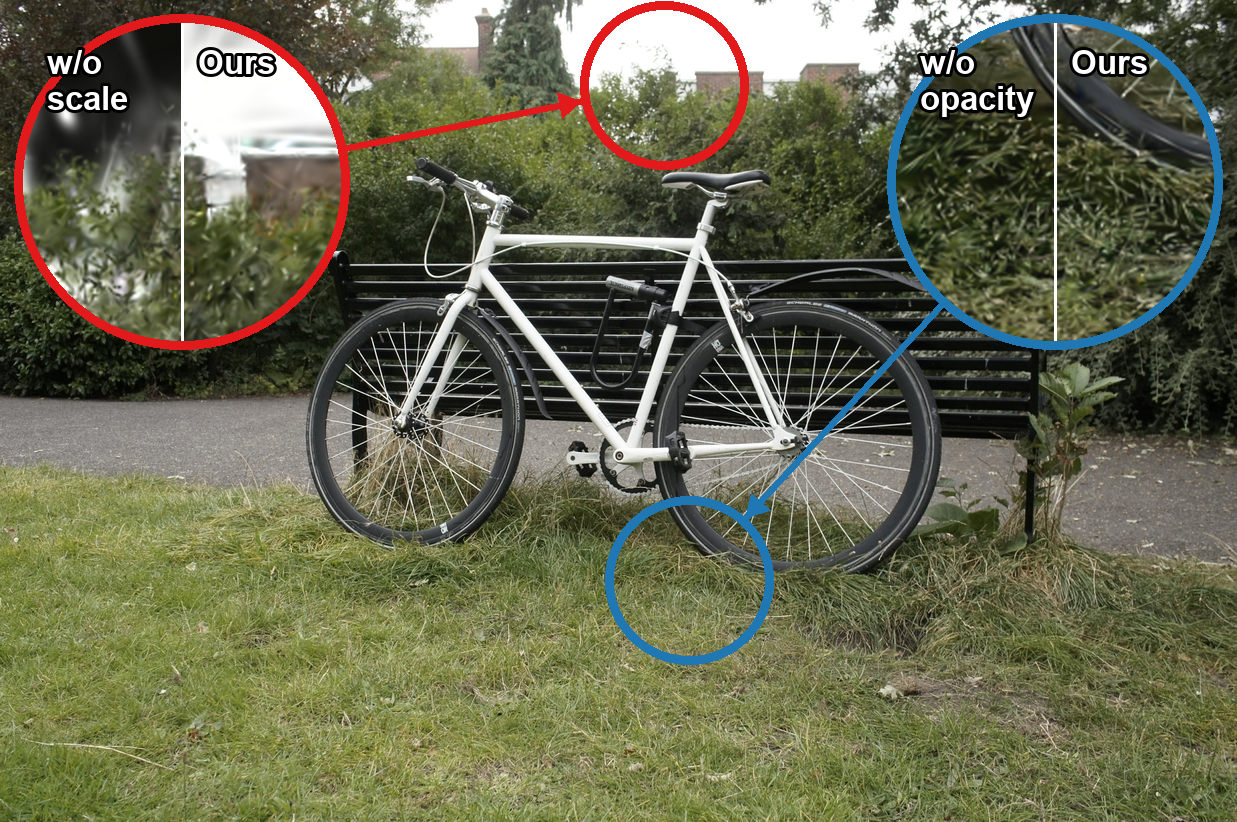}
  \caption{\RB{bicycle}}
\end{subfigure}
\hfill
\begin{subfigure}[t]{0.48\textwidth}
  \centering
  \includegraphics[width=\linewidth]
  {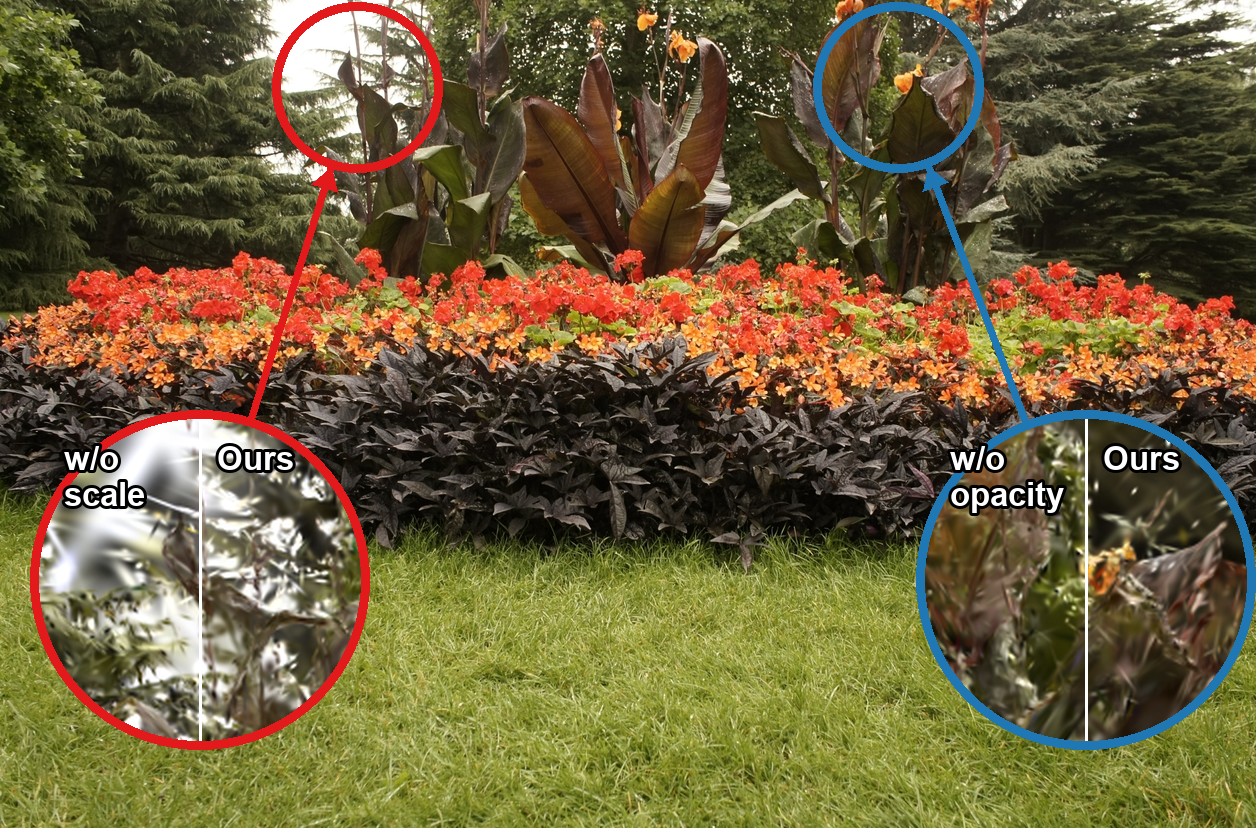}
  \caption{\RB{flowers}}
\end{subfigure}

\vspace{3pt}

\begin{subfigure}[t]{0.48\textwidth}
  \centering
  \includegraphics[width=\linewidth]
  {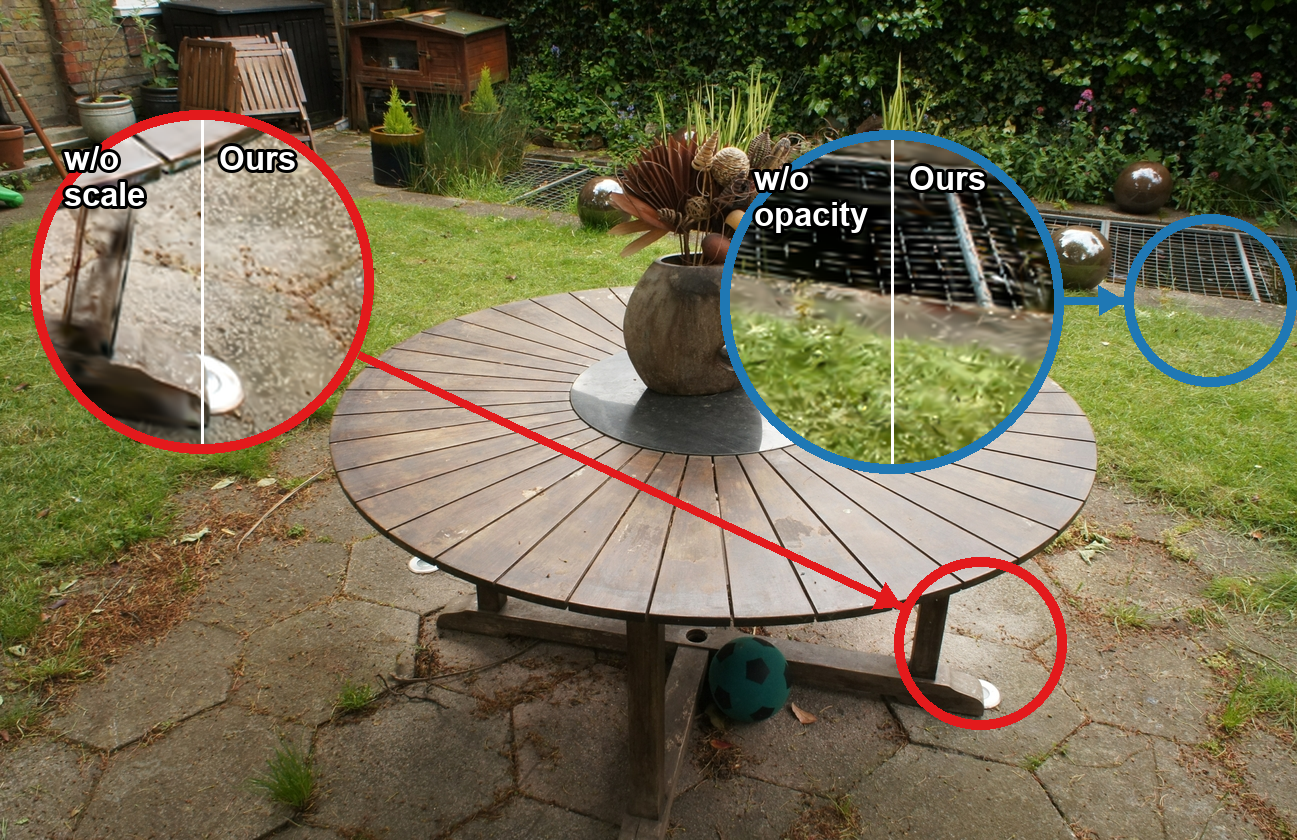}
  \caption{\RB{garden}}
\end{subfigure}
\hfill
\begin{subfigure}[t]{0.48\textwidth}
  \centering
  \includegraphics[width=\linewidth]
  {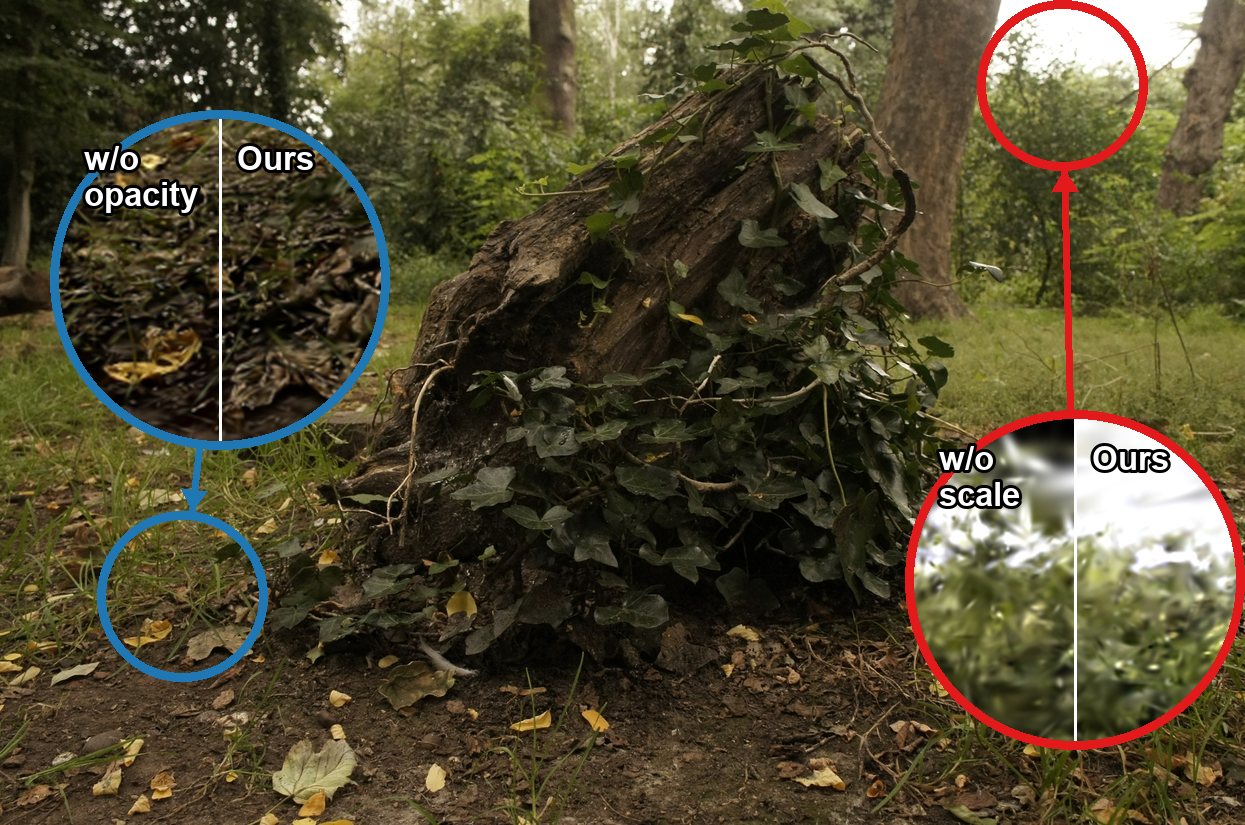}
  \caption{\RB{stump}}
\end{subfigure}

\vspace{3pt}

\begin{subfigure}[t]{0.48\textwidth}
  \centering
  \includegraphics[width=\linewidth]
  {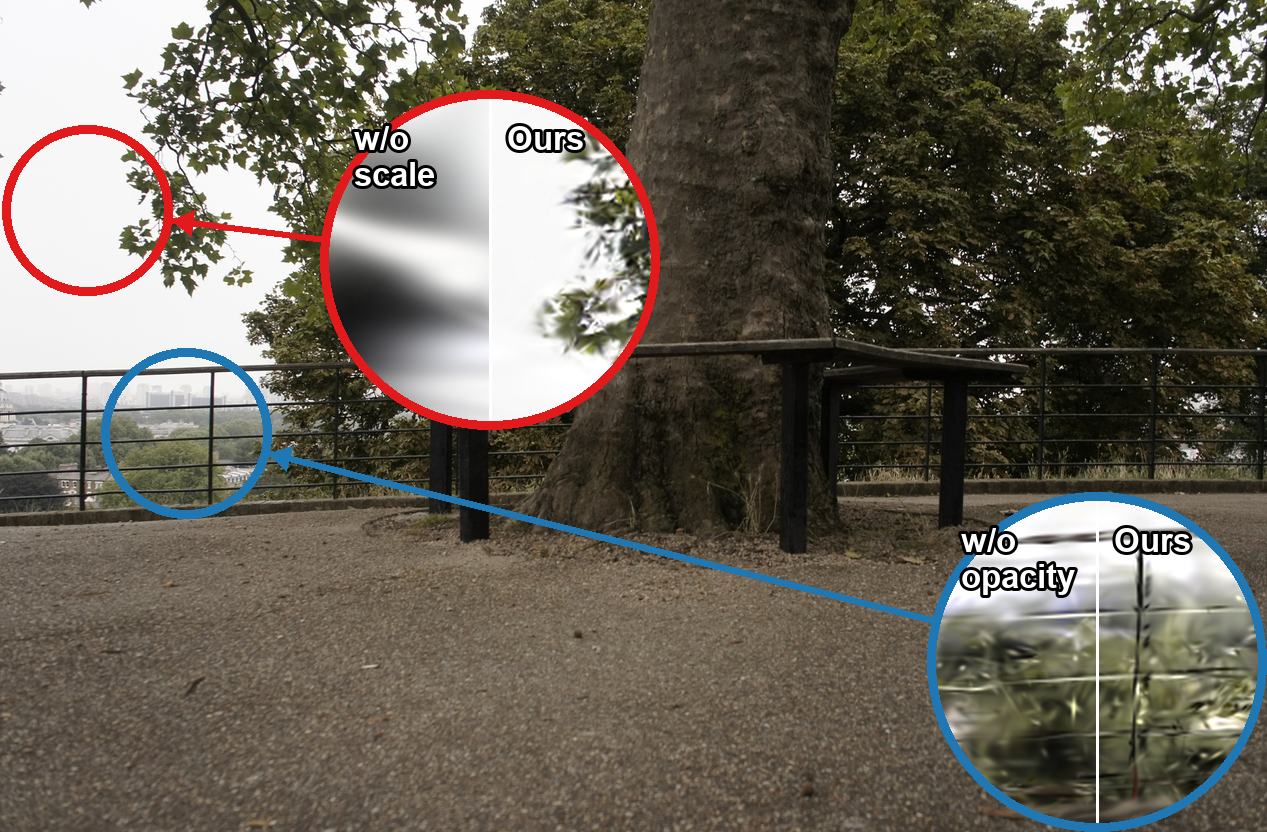}
  \caption{\RB{treehill}}
\end{subfigure}
\hfill
\begin{subfigure}[t]{0.48\textwidth}
  \centering
  \includegraphics[width=\linewidth]
  {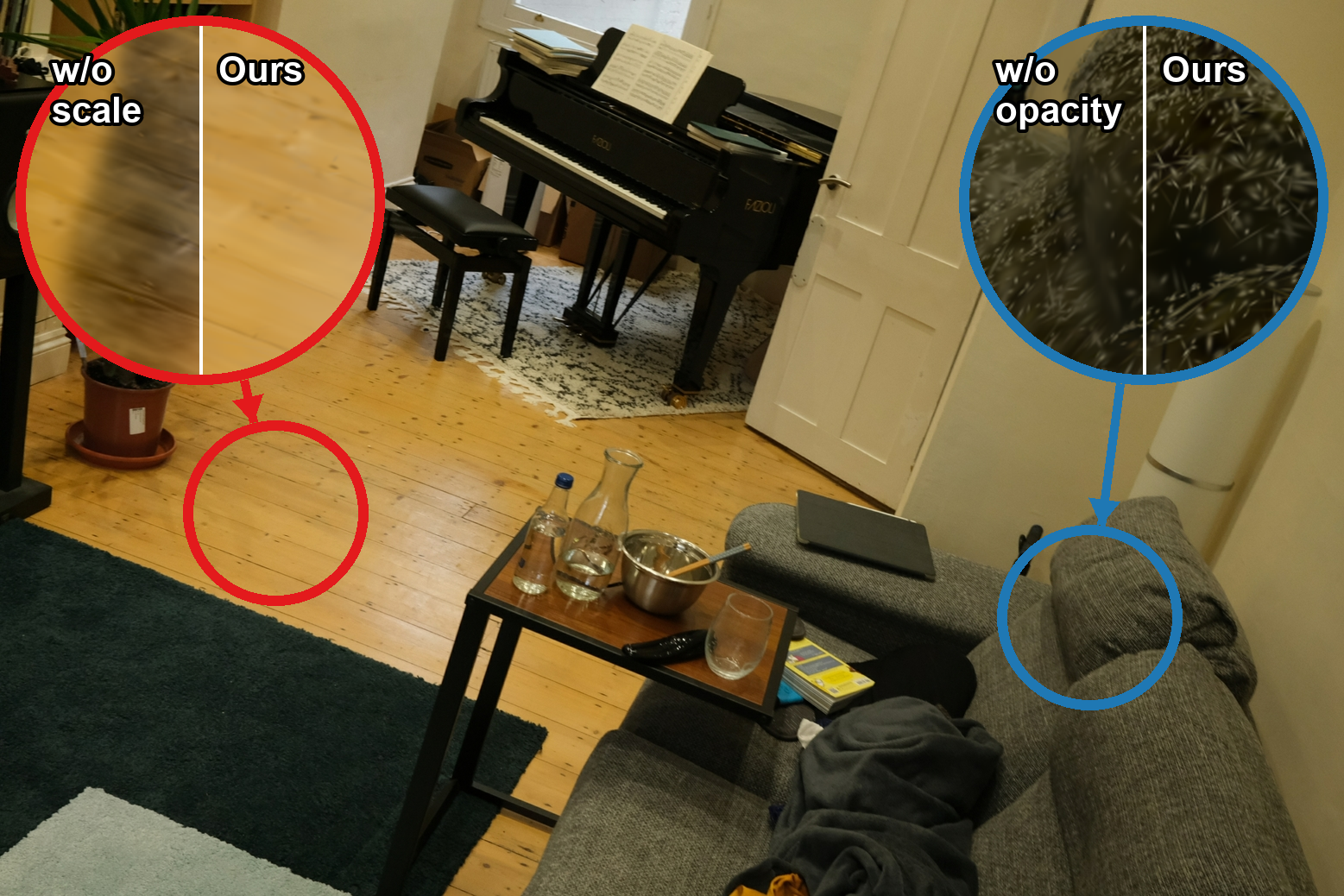}
  \caption{\RB{room}}
\end{subfigure}

\vspace{3pt}

\begin{subfigure}[t]{0.48\textwidth}
  \centering
  \includegraphics[width=\linewidth]
  {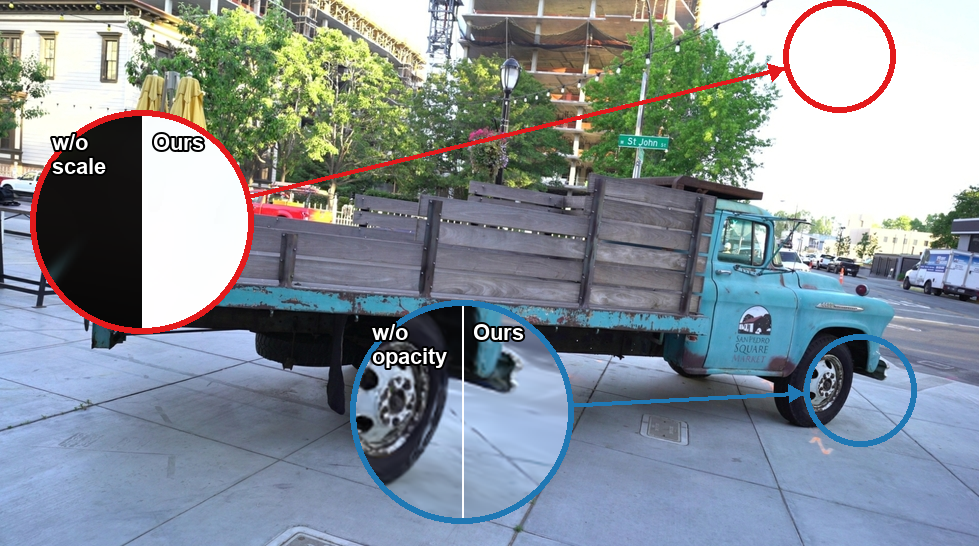}
  \caption{\RB{truck}}
\end{subfigure}
\hfill
\begin{subfigure}[t]{0.48\textwidth}
  \centering
  \includegraphics[width=\linewidth]
  {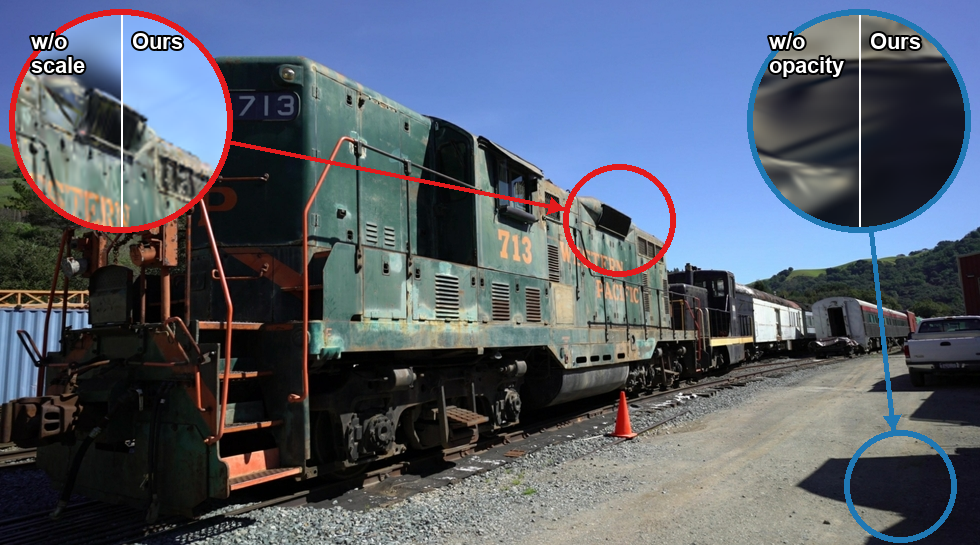}
  \caption{\RB{train}}
\end{subfigure}

\vspace{-3pt}

\caption{
\RB{Additional visual comparisons of different ablation
variants at a 90\% pruning ratio.
The red and blue insets compare VanishGS with
the variants without the scale and opacity paths,
respectively. Zoom in for details.}
}
\label{fig:ablation_sup}
\end{figure}

\noindent\RB{\textbf{Additional Ablation Visual Comparisons.}}
\RB{
To further examine the contributions of the two
disappearance paths, Fig.~\ref{fig:ablation_sup}
provides additional visual comparisons of the
ablation variants across different scenes under a
90\% pruning ratio.
The results show that removing the geometric path
introduces more noticeable rendering degradation,
while the opacity path provides complementary cues
for preserving local appearance details.
Combining both paths better preserves scene structures
and fine details, consistent with the quantitative
results reported in Table~\ref{tab:ablation_dualpath}
of the main paper.
}

\begin{figure}[t]
  \centering

  \begin{subfigure}[t]{0.95\textwidth}
    \centering
    \includegraphics[width=\linewidth]{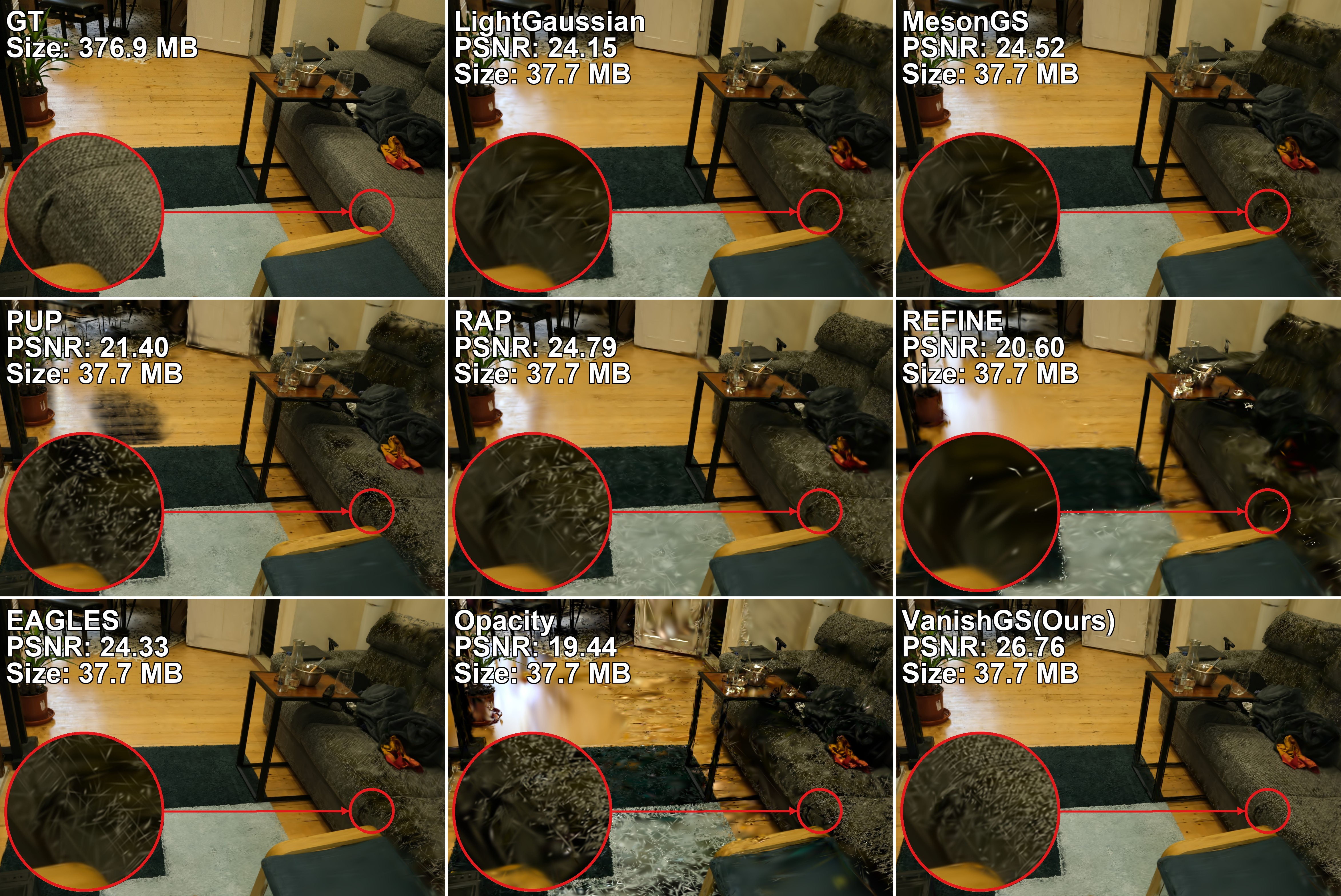}
    \caption{room}
    \label{fig:visual_a}
  \end{subfigure}

  \vspace{4pt}

  \begin{subfigure}[t]{0.95\textwidth}
    \centering
    \includegraphics[width=\linewidth]{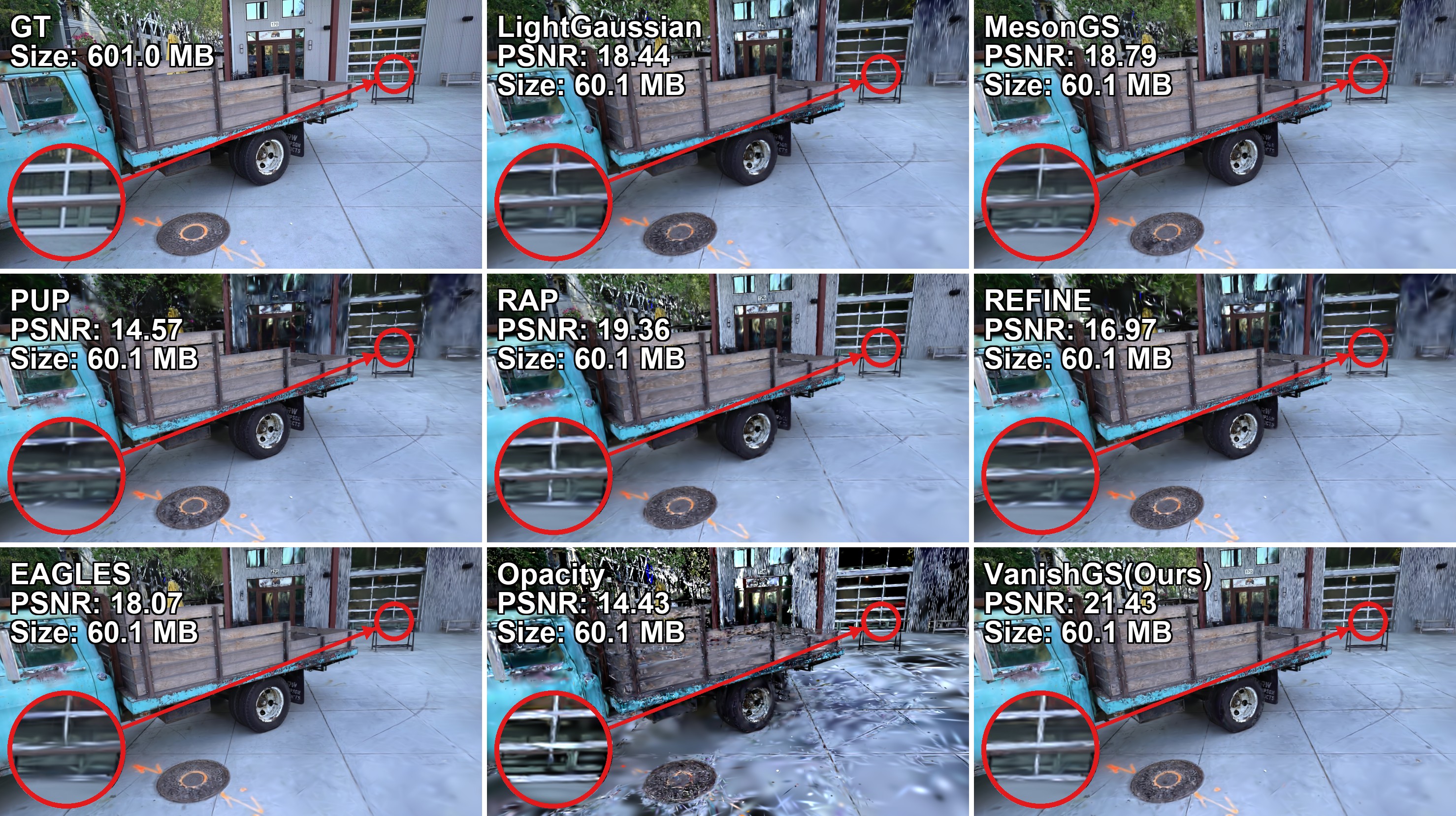}
    \caption{truck.}
    \label{fig:visual_b}
  \end{subfigure}

  \caption{
  Visual comparison after 90\% pruning. Zooming in for details.
  }
  \label{fig:visual_sup}
\end{figure}

\noindent\textbf{Additional Visual Comparisons.}
In addition to the representative visual comparison presented in Fig.~\ref{fig:visual} of the main paper, Fig.~\ref{fig:visual_sup} presents additional qualitative results across different scenes under a 90\% pruning ratio.
These results complement the visual examples in the main paper with additional scene-level and close-up comparisons.

\end{document}

%% file: math_commands.tex
\usepackage{amsmath,amsfonts,bm}

\def\eqref#1{equation~\ref{#1}}

\def\1{\bm{1}}

\def\vs{{\bm{s}}}

\DeclareMathAlphabet{\mathsfit}{\encodingdefault}{\sfdefault}{m}{sl}
\SetMathAlphabet{\mathsfit}{bold}{\encodingdefault}{\sfdefault}{bx}{n}

